\documentclass{article} %
\usepackage{iclr2027_conference,times}

\usepackage{amsmath,amsfonts,bm}

\def\eqref#1{equation~\ref{#1}}

\def\1{\bm{1}}

\DeclareMathAlphabet{\mathsfit}{\encodingdefault}{\sfdefault}{m}{sl}
\SetMathAlphabet{\mathsfit}{bold}{\encodingdefault}{\sfdefault}{bx}{n}

\usepackage{hyperref}
\usepackage{url}
\usepackage{adjustbox}
\usepackage{comment}
\usepackage{booktabs}
\usepackage{multirow}
\usepackage{float}
\usepackage{graphicx}
\usepackage{array}
\usepackage[table]{xcolor}
\usepackage{pifont}
\usepackage{siunitx}
\usepackage{listings}
\usepackage{capt-of}
\usepackage{makecell}
\usepackage{array}
\usepackage{tabularx}
\usepackage{tcolorbox}
\usepackage{xcolor}
\tcbuselibrary{listings,skins,breakable}

\definecolor{oursblue}{HTML}{EAF2F8}

\newcounter{asrfootnote}

\newsavebox{\costfigbox}
\newsavebox{\costtabbox}

\newsavebox{\AblLeftBox}
\newsavebox{\AblRightBox}
\newlength{\AblRowExtra}

\definecolor{promptbg}{RGB}{248,249,250}
\definecolor{promptframe}{RGB}{180,180,180}
\definecolor{prompttitle}{RGB}{60,60,60}

\lstdefinestyle{promptstyle}{
    basicstyle=\ttfamily\scriptsize,
    backgroundcolor=\color{promptbg},
    frame=none,
    breaklines=true,
    breakatwhitespace=false,
    columns=fullflexible,
    keepspaces=true,
    showstringspaces=false,
    xleftmargin=0.5em,
    xrightmargin=0.5em
}

\newtcblisting{promptbox}[2][]{
    enhanced,
    breakable,
    colback=promptbg,
    colframe=promptframe,
    boxrule=0.5pt,
    arc=2mm,
    left=1mm,
    right=1mm,
    top=1mm,
    bottom=1mm,
    title={#2},
    coltitle=prompttitle,
    fonttitle=\bfseries,
    listing only,
    listing options={style=promptstyle},
    #1
}

\title{OmniMemory: Towards Unified Omnimodal \\ Memory for Long-Horizon Interactive Assistants}

\iclrfinalcopy

\author{
\rule{0pt}{2mm}\\[-5mm]
\begin{tabular}{@{}l@{}}
\bfseries
Donghua Cai$^{1}$\textsuperscript{*} \quad
Yunfei Chu$^{2}$ \quad
Yongheng Deng$^{1}$\textsuperscript{\textdagger} \quad
Ruixun Liu$^{3}$\textsuperscript{*}
\\[1mm]
\bfseries
Yuxuan Wang$^{2}$ \quad
Hongcheng Liu$^{4}$\textsuperscript{*} \quad
Jin Xu$^{2}$\textsuperscript{\textdagger} \quad
Ju Ren$^{1}$
\\[1.5mm]
\normalfont
$^{1}$Tsinghua University, \quad
$^{2}$Alibaba Token Hub, Alibaba Group, \quad
$^{3}$Peking University
\\[1.5mm]
$^{4}$Shanghai Jiao Tong University
\end{tabular}
}

\begin{document}

\maketitle
\lhead{Under review}
\renewcommand{\thefootnote}{}\footnotetext{\textsuperscript{*}Work done during internship at Alibaba Group.\hspace{1em}\textsuperscript{\textdagger}Corresponding Authors.}\renewcommand{\thefootnote}{\arabic{footnote}}

\begin{abstract}
Long-horizon interactive assistants must repeatedly reason over audiovisual experiences that accumulate beyond finite context windows. Existing memory methods often prioritize visual observations and speech transcripts, underrepresenting richer auditory cues. Fragmented context, persistent interpretation errors, and perceptual information loss further limit memory reliability. We introduce OmniMemory, a training-free framework that builds evolving audiovisual memory with a unified omnimodal model. Progressive construction propagates scene and entity context across clips to build Episodic Memory, explicitly preserving visual events, speaker associations, utterance-aligned paralinguistic attributes, environmental sounds, and music. Retrospective auditing uses later evidence to revise earlier identity assignments and update affected records, while consolidation distills reusable knowledge into Core Memory. Query-aware routing reuses textual memories and selectively revisits source audiovisual clips in Native Memory when additional perceptual evidence is needed. Evaluations on M3-Bench-Robot, M3-Bench-Web, and VideoOdyssey-AV demonstrate the highest overall accuracy among evaluated systems, with substantial gains over memory baselines on Sound and Music questions. Ablations demonstrate the benefits of auditory fields, retrospective auditing, and complementary memory sources, while efficiency analysis shows a favorable trade-off among accuracy, construction overhead, and query costs. Code will be available at: \url{https://github.com/Donghua-Cai/OmniMemory}
\end{abstract}

\section{Introduction}

An interactive omnimodal agent does not experience the world one query at a time. It continuously observes people, conversations, events, sounds, and their interactions, while future questions may refer to any of these observations long after they occurred. Advanced omnimodal models~\citep{team2026qwen3,cui2026minicpm} provide a foundation for audiovisual assistants in embodied and egocentric settings~\citep{fan2025embodied,yang2026egocentric}. This setting fundamentally differs from conventional video understanding, where the relevant evidence is typically contained within a bounded input. As interactions accumulate over potentially unbounded horizons, an agent must transform a continuous stream of audiovisual experience into memory that remains useful for future reasoning despite finite context windows and limited computation~\citep{yang2025egolife,long2026seeing}. The central challenge is therefore not simply how to retrieve past information, but \textit{how to construct, evolve, and access memory from continuously arriving omnimodal experience}.

\begin{figure*}[t]
    \centering
    \includegraphics[width=\textwidth]{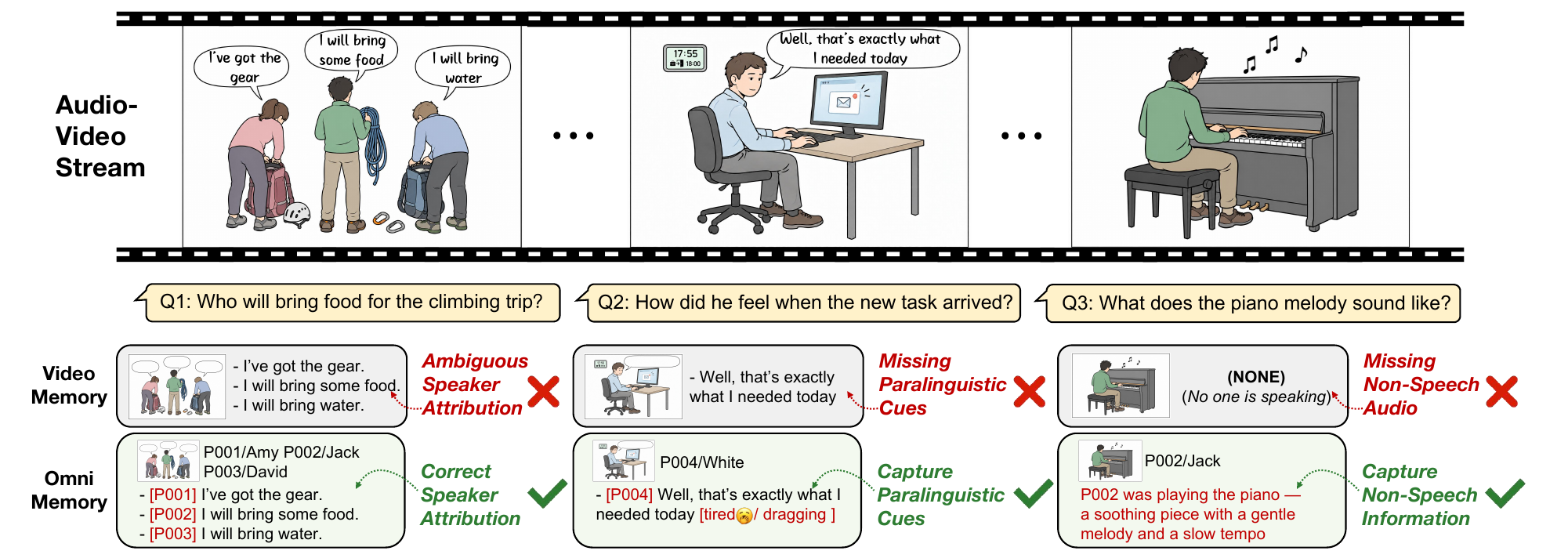}
    \par\vspace{-6pt}
    \caption{\textbf{OmniMemory preserves auditory information beyond transcripts.}
    The examples contrast a memory representation limited to visual observations and ASR transcripts with OmniMemory, which explicitly retains speaker associations (left), paralinguistic attributes paired with utterances (middle), and non-speech acoustic information (right) for subsequent recall.}
    \label{fig:concept}
    \vspace{-12pt}
\end{figure*}

This challenge is particularly important for audiovisual interaction because the information required by future queries is not known when an observation is first encountered. Visual observations may identify people and events, while speech conveys explicit content; meanwhile, speaker identity, vocal tone, laughter, background sounds, and music can provide information that is equally important for interpreting what happened. For example, a later query may ask who made an utterance, whether a statement was delivered sarcastically, or what instrument was being played in the background (\mbox{Figure~\ref{fig:concept}}).
 A memory restricted to visual descriptions and speech transcripts can preserve semantic content while losing the perceptual evidence needed to answer such questions. Effective omnimodal memory therefore needs to preserve not only \textit{what was said or seen}, but also \textit{who said it, how it was said, what was happening around it, and the underlying audiovisual evidence}.

Existing approaches to long-horizon video understanding primarily address memory through visual caches, feature banks, or external retrieval stores~\citep{chen2026scaling,luo2025video,zhang2024flash,fan2024videoagent}. Recent memory-based systems such as WorldMM and HippoMM~\citep{yeo2026worldmm,lin2026hippomm} organize visual observations and speech transcripts into retrievable memories. M3-Agent~\citep{long2026seeing} still relies on separate ASR and speaker identification, exposing memory construction to upstream errors. More broadly, existing memory systems remain vulnerable to fragmented cross-clip context, persistent interpretation errors, and perceptual information loss during textualization, highlighting three properties of continuous audiovisual experience. First, \textit{context is accumulated over time}: an entity or event may span multiple observations and cannot always be fully understood from an individual clip. Second, \textit{memory is revisable}: later observations may provide evidence that clarifies an earlier transcription, speaker assignment, or event interpretation. Third, \textit{memory is inherently lossy}: textualized memories may omit perceptual details that are irrelevant to one query but essential to another. These properties suggest that effective omnimodal memory should not be a static archive, but a continuously evolving representation that can be refined and, when necessary, grounded back to its original audiovisual evidence.

We introduce \textbf{OmniMemory}, a training-free framework for building such evolving memory from continuous audiovisual interactions. We treat memory as a \textit{progressive, revisable, and evidence-grounded representation} rather than a collection of independent retrieval records. OmniMemory maintains three complementary forms of memory. \textit{Episodic Memory} preserves detailed audiovisual experiences as the primary evidence layer, explicitly recording visual events, entity references, utterance-aligned paralinguistic attributes, environmental sounds, and music. \textit{Core Memory} consolidates stable information across episodes so that frequently reused knowledge can be accessed without repeatedly reconstructing it from individual observations. \textit{Native Memory} retains the original audiovisual clips, providing perceptual evidence when textual memories are insufficient.

Building such memory requires more than storing these representations. We therefore develop three mechanisms corresponding to the evolving nature of audiovisual experience. First, \textit{Progressive Memory Construction} propagates contextual state and entity information across incoming observations, allowing fragmented evidence to be accumulated into coherent memories as interactions unfold. Second, \textit{Retrospective Consolidation \& Auditing} allows later evidence to revise and validate earlier records, addressing ambiguities that cannot be resolved at the moment an observation is first processed. This makes memory \textit{revisable rather than append-only}. Third, \textit{Query-Aware Memory Routing} dynamically determines the appropriate level of evidence for each query: consolidated knowledge is used when sufficient, detailed episodic observations are retrieved when necessary, and the original audiovisual content is replayed only when the available textual memories cannot support reliable reasoning. In this way, OmniMemory separates the persistence of experience from the cost of repeatedly perceiving it, while retaining access to the original evidence when needed.

We evaluate OmniMemory on M3-Bench-Robot, M3-Bench-Web, and VideoOdyssey-AV. We compare against agentic, retrieval-augmented, and memory-based approaches, with full-video base models serving as references on the finite benchmark inputs. OmniMemory achieves the highest overall accuracy among the evaluated methods across all three benchmarks, with particularly pronounced improvements on Sound and Music questions. These results demonstrate that explicitly preserving auditory information beyond transcripts is important for long-horizon omnimodal understanding. Further ablations demonstrate the performance benefits of progressively constructed audiovisual memories, retrospective auditing, and query-aware access to complementary memory sources. We analyze the trade-off between memory construction overhead and online audiovisual replay.

Our main contributions are summarized as follows:
\begin{itemize}
\item We formulate long-horizon omnimodal memory as a \textit{progressive, revisable, and evidence-grounded} construction problem, and introduce \textbf{OmniMemory}, a training-free framework that transforms continuous audiovisual experience into evolving, reusable memories.

\item We develop a unified memory pipeline that progressively accumulates contextual evidence, retrospectively audits and consolidates earlier memories, and adaptively routes queries from consolidated knowledge to detailed episodes and native audiovisual evidence.

\item We preserve auditory evidence beyond transcripts, including speaker associations, utterance-aligned paralinguistic attributes, environmental sounds and music, and show gains on three audiovisual benchmarks, especially in non-speech auditory understanding.

\end{itemize}

\section{Related Work}

\textbf{Long-Horizon Multimodal Understanding}. Long-horizon video understanding requires preserving task-relevant evidence under limited context and computation. Compact representations and streaming memory expand temporal coverage by reducing the information processed or retained at each step~\citep{song2024moviechat,shen2024longvu,li2026videochat,zhang2024flash}. Retrieval and active perception complement these strategies by making detailed evidence selectively accessible according to the current query~\citep{luo2025video,jeong2025videorag,xue2025adavideorag,xing2026native}. Recent studies extend this problem to day-, week-, and month-scale recordings~\citep{tian2025ego,chen2026towards}. For potentially unbounded streams, however, bounded representations can lose details needed by future queries, while query-driven retrieval alone does not determine how an ever-growing history is retained and organized. This motivates persistent external memory that incrementally transforms observations into records reusable across contexts and queries.

\textbf{Memory-Augmented Multimodal Agents}. Agent memory systems organize accumulated information for reuse across interactions~\citep{zhong2024memorybank,chhikara2025mem0,xu2025mem}. Multimodal systems extend this principle by combining semantic abstractions with entity-linked or modality-specific evidence~\citep{long2026seeing,yeo2026worldmm,lin2026hippomm}. The usefulness of such memory depends on both the audiovisual information it retains and the connections it establishes across observations. Speech content alone cannot capture paralinguistic cues or non-speech sounds that may be relevant to subsequent questions, making the representation of auditory experience an important part of memory construction. Meanwhile, persistent entity representations and contextual memory allow observations from different clips to contribute to coherent identities and narratives~\citep{long2026seeing,fan2025embodied,zhang2024mm,he2024storyteller}. OmniMemory brings these considerations together through entity-linked episodic records that explicitly describe speech content, paralinguistic cues, and non-speech sounds, while retaining source audiovisual clips for direct inspection when textual memories provide insufficient evidence.

\textbf{Native Omnimodal Models}. Native omnimodal models such as Qwen3.5-Omni~\citep{team2026qwen3} and MiniCPM-o 4.5~\citep{cui2026minicpm} jointly process text, vision, and audio, providing a foundation for audiovisual assistants. Recent benchmarks further evaluate joint audiovisual understanding across diverse tasks and temporal scales~\citep{li2025omnibench,geng2025longvale,he2026videoodyssey}. For continuously operating assistants, these perceptual capabilities need to be complemented by mechanisms that retain and update relevant experiences beyond the active context. OmniMemory builds on native omnimodal perception with a persistent memory layer that preserves auditory cues, connects observations across clips, and supports revision of stored records.

\begin{figure*}[t]
    \centering
    \includegraphics[width=\textwidth]{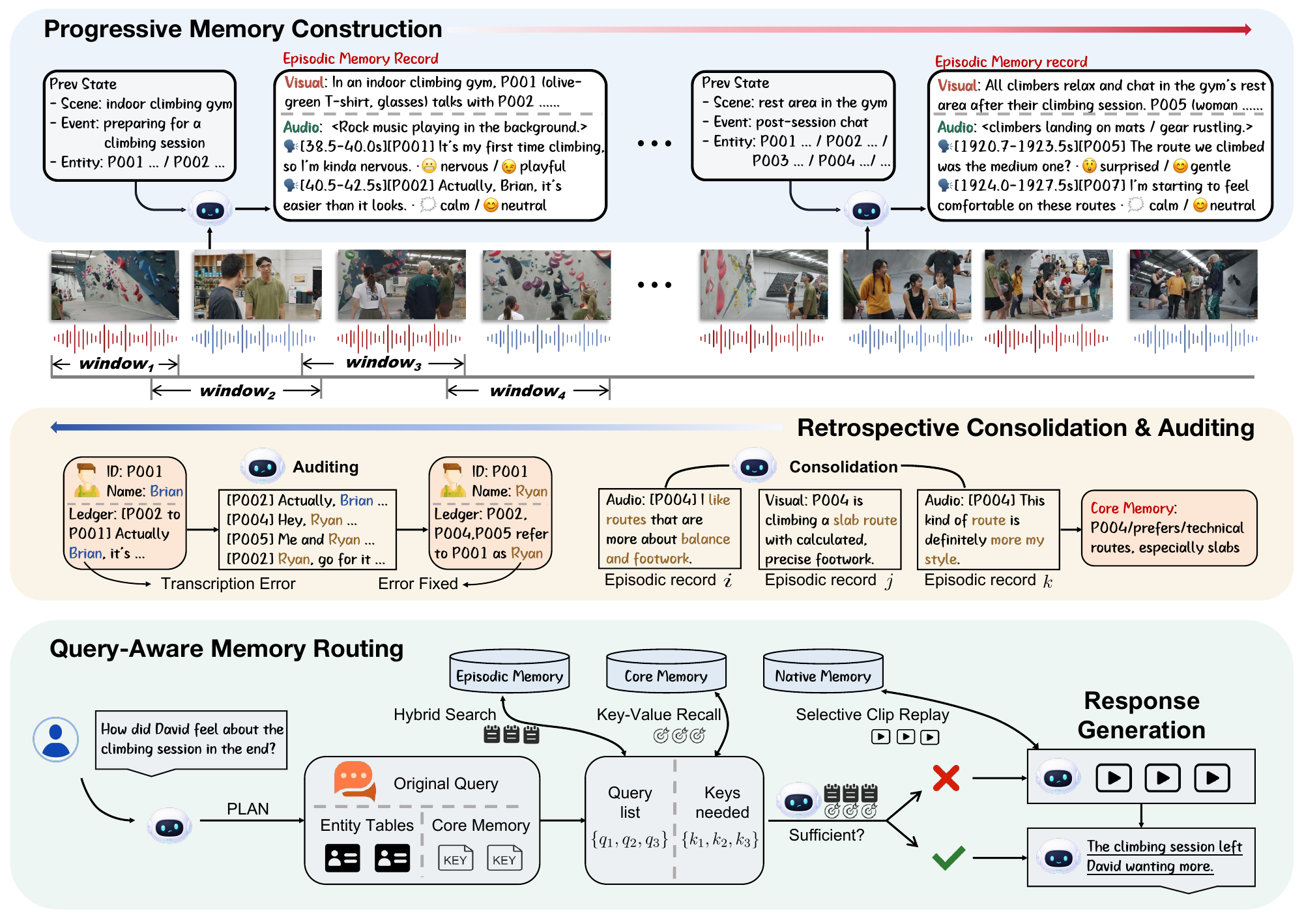}
    \par\vspace{-6pt}
    \caption{\textbf{Overview of OmniMemory.}
\textbf{Progressive Memory Construction} builds Episodic Memory through joint audiovisual extraction from overlapping clips with propagated context.
\textbf{Retrospective Consolidation \& Auditing} uses cross-clip evidence to refine records and distill stable knowledge into Core Memory.
\textbf{Query-Aware Memory Routing} retrieves relevant episodic and core memories and replays source clips from Native Memory when stored evidence is insufficient.}
    \label{fig:main}
    \vspace{-6pt}
\end{figure*}

\section{OmniMemory}
\label{sec:method}
As illustrated in Figure~\ref{fig:main}, we maintain three complementary memory banks: Episodic Memory $\mathcal{M}^{\mathrm{episodic}}$ stores contextual audiovisual observations as textual records, explicitly preserving auditory information beyond speech transcripts; Core Memory $\mathcal{M}^{\mathrm{core}}$ stores stable knowledge distilled from accumulated experiences; and Native Memory $\mathcal{M}^{\mathrm{native}}$ retains source audiovisual clips. As new clips arrive, \textit{Progressive Memory Construction} builds episodic records while propagating contextual state and entity information across clips. Periodic \textit{Retrospective Consolidation \& Auditing} revises existing records using cross-clip evidence and consolidates stable knowledge into Core Memory. When a query arrives, \textit{Query-Aware Memory Routing} retrieves relevant episodic observations and core knowledge, invoking replay from Native Memory when the textual evidence is judged insufficient. This separates incremental memory maintenance from query-driven access, allowing accumulated experience to be reused across subsequent interactions. We denote the omnimodal model by $\Phi$ and use subscripts to distinguish the task-specific operations described below.

\subsection{Progressive Memory Construction}

We incrementally build Episodic Memory from an audiovisual stream $V$. Using a sliding window, we obtain a temporally ordered sequence of clips $(C_i)_{i=1}^{N}$, where $N$ denotes the number of clips processed so far and grows as new observations arrive. Adjacent clips overlap by a duration $\delta$. This overlap provides shared audiovisual evidence around clip boundaries, mitigating the effects of truncated utterances and sound events while supporting continuity across clips.

To interpret each clip in the context of preceding observations, we maintain a summary state $\mathcal{S}_{i-1}$ and a global entity roster $\mathcal{G}_{i-1}$. The summary state captures the current scene and ongoing events, while the roster maintains persistent entity identifiers and associated information for recognizing entities across clips. Conditioned on this context, the omnimodal model jointly interprets the visual and auditory content of $C_i$, producing an episodic record and updated state:
\begin{equation}
    (m_i,\mathcal{S}_i,\mathcal{G}_i)
    =
    \Phi_{\mathrm{build}}(C_i\mid \mathcal{S}_{i-1},\mathcal{G}_{i-1}),
    \label{eq:memory-build}
\end{equation}
where $m_i$ is the clip's textual record, and $\mathcal{S}_i$ and $\mathcal{G}_i$ propagate context and entity information.

Each episodic record organizes three types of observations. Visual descriptions capture events and entity actions. Speech records associate each utterance with its temporal span, speaker identity, transcript, and corresponding paralinguistic attributes, such as emotion and tone. Non-speech descriptions explicitly capture environmental sounds and music. Entity references in visual descriptions and speech records are linked to the global roster, connecting what is seen and heard to consistent identities. Transcription, speaker attribution, and the extraction of paralinguistic and acoustic information are performed within the joint audiovisual construction operation.

We accumulate these records as Episodic Memory $\mathcal{M}^{\mathrm{episodic}}=\{m_1,m_2,\ldots,m_N\}$ and retain the source clips as Native Memory $\mathcal{M}^{\mathrm{native}}=\{C_1,C_2,\ldots,C_N\}$. Each episodic record links to its source clip, enabling later retrieval of the original audiovisual evidence for replay. The evolving summary state and entity roster provide context for interpreting subsequent clips.

\subsection{Retrospective Consolidation \& Auditing}

OmniMemory separates persistent entity tracking from revisable identity assignments: person IDs anchor observations across clips, while their associated identities can be corrected as evidence accumulates. Every $R$ clips, we audit history $\mathcal{H}_k=\{m_i\}_{i=1}^{kR}$ and roster $\mathcal{G}_{kR}$ using a bounded dialogue sample and active entity set (Appendix~\ref{app:baseline}). The audit re-infers identity assignments through cross-clip self-introductions and address--response cues, distinguishing speakers from addressees to resolve ambiguities in isolated name mentions.

Evidence and entity links preserved in episodic records and the roster allow later information to be traced back to earlier observations. When new evidence supports a revised interpretation, auditing overrides earlier assignments and propagates the corrections to the roster and affected records:
\begin{equation}
    (\widetilde{\mathcal{H}}_k,\widetilde{\mathcal{G}}_{kR})
    =
    \Phi_{\mathrm{audit}}
    (\mathcal{H}_k,\mathcal{G}_{kR}),
    \label{eq:memory-audit}
\end{equation}
where tildes denote revised versions. Errors introduced much earlier in the stream remain correctable beyond the latest batch. This complements progressive construction: past context guides the interpretation of new observations, while new evidence revises the interpretation of past observations.

We then consolidate the revised recent batch $\widetilde{\mathcal{B}}_k=\{\widetilde{m}_{(k-1)R+1},\ldots,\widetilde{m}_{kR}\}$ into reusable knowledge about entity roles, preferences, and relationships:
\begin{equation}
    \Delta\mathcal{M}^{\mathrm{core}}_k
    =
    \Phi_{\mathrm{consolidate}}
    (\widetilde{\mathcal{B}}_k,\widetilde{\mathcal{G}}_{kR}).
    \label{eq:memory-consolidation}
\end{equation}
Consolidation combines related observations and merges redundant information into Core Memory as key--value entries, such as \texttt{<David/role>-<Engineer>}, incorporating the revised entity associations into the resulting facts. Episodic records remain available for contextual retrieval.

\subsection{Query-Aware Memory Routing}

Textual memories enable efficient reuse of past observations and consolidated knowledge, but may omit perceptual details needed by a query. Native audiovisual replay provides access to such details at a higher token cost. We therefore first retrieve relevant textual evidence and invoke replay only when the model judges the available information insufficient.

Given a query $q$, we plan memory access from bounded working sets of entities $\mathcal{G}$ and Core Memory keys $\mathcal{M}^{\mathrm{core}}_{\mathrm{keys}}$, maintained by activity- and recency-weighted eviction:
\begin{equation}
    (\mathcal{Q}_q,\mathcal{G}_q,\mathcal{K}_q)
    =
    \Phi_{\mathrm{plan}}
    (q,\mathcal{G},\mathcal{M}^{\mathrm{core}}_{\mathrm{keys}}),
    \label{eq:memory-plan}
\end{equation}
where $\mathcal{Q}_q=\{q_1,\ldots,q_n\}$ contains reformulated or decomposed queries for episodic retrieval, $\mathcal{G}_q$ contains relevant entity information, and $\mathcal{K}_q$ specifies the core keys to access. 

For Episodic Memory, we perform dense embedding retrieval and BM25 retrieval~\citep{robertson2009probabilistic} for each subquery $q_j$, combining their rankings through reciprocal rank fusion (RRF)~\citep{cormack2009reciprocal}. Dense retrieval captures semantic similarity beyond exact wording, while BM25 adds lexical evidence.
We merge and deduplicate the results across subqueries, retaining at most $\Lambda$ episodic records to form $\mathcal{R}^{\mathrm{episodic}}_q$. For Core Memory, we directly retrieve the entries associated with the selected keys $\mathcal{K}_q$ to form $\mathcal{R}^{\mathrm{core}}_q$.
We retain episodic retrieval rankings and source clip links for replay.

Conditioned on retrieved memories and entity information, the model answers directly or requests replay, optionally providing a retrieval hint $q_{\mathrm{hint}}$ specifying audiovisual content to inspect:
\begin{equation}
    \Phi_{\mathrm{answer}}
    (q,\mathcal{G}_q,\mathcal{R}^{\mathrm{episodic}}_q,\mathcal{R}^{\mathrm{core}}_q)
    =
    \begin{cases}
        a, & \text{if judged sufficient},\\
        (\mathrm{REPLAY},q_{\mathrm{hint}}), & \text{otherwise},
    \end{cases}
    \label{eq:memory-answer}
\end{equation}
where $a$ denotes the generated answer and $q_{\mathrm{hint}}$ may be empty without additional retrieval guidance.

Upon a replay request, we use $q_{\mathrm{hint}}$, when available, to retrieve candidate clips relevant to the requested audiovisual evidence. We supplement these candidates with source clips selected according to the episodic retrieval ranking. We merge and deduplicate the candidates, selecting up to $K$ distinct source clips from Native Memory to form $\mathcal{C}_q\subseteq\mathcal{M}^{\mathrm{native}}$. The omnimodal model then inspects the selected audiovisual content and generates the answer:
\begin{equation}
    a=\Phi_{\mathrm{replay}}(q,\mathcal{C}_q,\mathcal{G}_q,\mathcal{R}^{\mathrm{episodic}}_q,\mathcal{R}^{\mathrm{core}}_q)
    \label{eq:memory-replay}
\end{equation}

\section{Experiments}

\subsection{Datasets and Evaluation}

We evaluate OmniMemory on M3-Bench-Robot, M3-Bench-Web, and VideoOdyssey-AV. M3-Bench~\citep{long2026seeing} assesses memory-based reasoning using robot-perspective interaction recordings and diverse web videos, closely matching our target assistant scenarios. VideoOdyssey-AV~\citep{he2026videoodyssey} provides a stress test through ultra-long videos and explicitly assesses non-speech audio through its Sound and Music categories. We follow the official LLM-as-a-judge protocol for M3-Bench~\citep{long2026seeing} and report exact-match accuracy for VideoOdyssey-AV's multiple-choice questions. Further dataset and evaluation details are provided in Appendix~\ref{app:datasets}.

\subsection{Baselines}

We compare OmniMemory with three groups of baselines. (1) \textit{Base models} directly answer questions from visual or audiovisual inputs; we evaluate Qwen2.5-VL-7B$_{+\mathrm{ASR}}$~\citep{bai2025qwen25vltechnicalreport}, Qwen2.5-Omni-7B~\citep{xu2025qwen25omnitechnicalreport}, Qwen3.5-Omni-Plus~\citep{team2026qwen3}, and Gemini-3.1-Pro~\citep{google2026gemini31pro}. (2) \textit{Trained agentic and memory methods} incorporate trained components for long-video processing, memory, or agentic reasoning; we include VideoChat-Flash$_{+\mathrm{ASR}} $~\citep{li2026videochat}, Flash-VStream$_{+\mathrm{ASR}}$~\citep{zhang2024flash}, M3-Agent~\citep{long2026seeing}, and OmniAgent~\citep{xing2026native}. (3) \textit{Training-free RAG and memory methods} augment pretrained models through retrieval and memory mechanisms; we consider Video-RAG~\citep{luo2025video}, VideoARM~\citep{yin2026videoarm}, HippoMM~\citep{lin2026hippomm}, and WorldMM~\citep{yeo2026worldmm}. The subscript $_{+\mathrm{ASR}}$ denotes variants supplemented with speech transcripts. We include full-video inference with base models as a reference, using the entire video at query time. Our primary comparisons are against agentic, retrieval-augmented, and memory-based methods, reflecting our focus on organizing and reusing an expanding audiovisual history. More details are provided in Appendix~\ref{app:baseline}.

\begin{table*}[t]
\centering
\caption{\textbf{Main results on M3-Bench-Robot and M3-Bench-Web.}
ME, MH, CM, PU, and GK denote multi-evidence reasoning, multi-hop reasoning, cross-modal reasoning, person understanding, and general knowledge extraction, respectively.
The subscript $_{+\mathrm{ASR}}$ indicates that speech transcripts generated by Qwen3.5-Omni-Plus are provided as additional input.}
\label{tab:main_results}

\resizebox{\textwidth}{!}{
\begin{tabular}{
    l c
    ccccc >{\columncolor{gray!12}}c
    ccccc >{\columncolor{gray!12}}c
}
\toprule
\multirow{2}{*}{\textbf{Method}}
&
& \multicolumn{6}{c}{\textbf{M3-Bench-Robot}}
& \multicolumn{6}{c}{\textbf{M3-Bench-Web}} \\

\cmidrule(lr){3-8}
\cmidrule(lr){9-14}

&
& ME & MH & CM & PU & GK & \multicolumn{1}{c}{\textbf{All}}
& ME & MH & CM & PU & GK & \multicolumn{1}{c}{\textbf{All}} \\

\midrule

\multicolumn{14}{c}{
    {\textit{Base Models (Full-Video References)}}
} \\

Qwen2.5-VL-7B$_{\scriptscriptstyle +\mathrm{ASR}}$
& 7B
&  44.7 & 43.5 & 40.3 & 59.5 & 30.6 & 44.7 
&  52.1 & 43.7 & 44.6 & 63.3 & 57.1 & 54.5 \\

Qwen2.5-Omni-7B
& 7B
& 35.4 & 29.4 & 32.4 & 48.7 & 21.4 & 33.8
& 37.5 & 22.5 & 33.8 & 51.9 & 30.0 & 37.2 \\

Qwen3.5-Omni-Plus
& --
& 51.5 & 41.2 & 52.3 & 66.4 & 33.6 & 50.9
& 67.5 & 67.5 & 67.1 & 76.4 & 65.5 & 69.2 \\

Gemini-3.1-Pro
& --
& 55.8 & 50.6 & 52.7 & 68.4 & 36.1 & 54.1
& 69.0 & 66.4 & 69.5 & 75.5 & 71.4 & 71.3 \\

\midrule

\multicolumn{14}{c}{
    {\textit{Trained Agentic \& Memory Methods}}
} \\

VideoChat-Flash$_{\scriptscriptstyle +\mathrm{ASR}}$
& 7B
& 47.6 & 45.9 & 45.4 & 63.5 & 28.1 & 45.8
& 51.9 & 44.6 & 49.6 & 63.4 & 55.4 & 54.6 \\

Flash-VStream$_{\scriptscriptstyle +\mathrm{ASR}}$
& 7B
& 42.5 & 40.0 & 41.0 & 54.4 & 26.9 & 41.0
& 45.2 & 34.9 & 39.1 & 54.7 & 47.9 & 46.7\\

M3-Agent
& 7B/32B
& 31.7 & 28.2 & 30.9 & 43.1 & 22.3 & 31.8
& 42.5 & 28.0 & 44.8 & 59.0 & 54.7 & 48.7\\ 

OmniAgent
& 7B
& 36.8 & 28.2 & 35.1 & 48.4 & 19.6 & 34.2 
& 45.0 & 38.0 & 46.3 & 57.5 & 47.3 & 48.4\\

\midrule

\multicolumn{14}{c}{
    {\textit{Training-Free RAG \& Memory Methods}}
} \\

Video-RAG
& --
& 54.6 & 61.2 & 53.8 & 71.5 & 34.3 & 54.2 
& 63.7 & 62.7 & 60.2 & 75.2 & 64.7 & 66.2 \\

VideoARM
& --
& 26.5 & 25.9 & 26.9 & 35.6 & 17.7 & 26.6
& 48.5 & 32.7 & 49.6 & 59.0 & 45.6 & 48.0\\

HippoMM
& --
& 42.3 & 48.2 & 40.3 & 60.6 & 24.2 & 41.5
& 51.4 & 40.8 & 51.6 & 66.0 & 52.2 & 54.0 \\

WorldMM
& --
& 45.4 & 48.2 & 43.9 & 61.5 & 31.5 & 45.8
& 54.1 & 45.7 & 51.8 & 63.2 & 52.0 & 54.5\\

\midrule

\rowcolor{oursblue}
\textbf{OmniMemory}
& \textbf{--}
& 57.0 & 54.1 & 55.0 & 63.9 & 49.2 & \textbf{56.7}
& 65.3 & 66.9 & 68.8 & 77.5 & 75.4 & \textbf{71.5} \\

\bottomrule
\end{tabular}
}

\end{table*}

\begin{table*}[t]
\centering
\caption{\textbf{Main results on VideoOdyssey-AV.}
We report performance across four high-level capability dimensions
(Perception, Cognition, Summarization, and Temporal),
three audio categories (Speech, Sound, and Music),
and the overall score. The subscript $_{+\mathrm{ASR}}$ indicates that speech transcripts generated by Qwen3.5-Omni-Plus are provided as additional input.}
\label{tab:main_results_vo}

\resizebox{\textwidth}{!}{
\begin{tabular}{l c cccc ccc >{\columncolor{gray!12}}c}
\toprule

\multirow{2}{*}{\textbf{Method}}
&
& \multicolumn{4}{c}{\textbf{Capability}}
& \multicolumn{3}{c}{\textbf{Audio Type}}
& \multicolumn{1}{c}{\multirow{2}{*}{\textbf{All}}} \\

\cmidrule(lr){3-6}
\cmidrule(lr){7-9}

&
& Perception
& Cognition
& Summ.
& Temporal
& Speech
& Sound
& Music
& \multicolumn{1}{c}{} \\

\midrule

\multicolumn{10}{c}{\textit{Base Models (Full-Video References)}} \\

Qwen2.5-VL-7B$_{\scriptscriptstyle +\mathrm{ASR}}$
& 7B
& 34.2 & 34.8 & 44.0 & 31.1 & 38.8 
& 27.9 & 24.8 & 34.3   \\

Qwen2.5-Omni-7B
& 7B
& 30.1 & 30.0 & 44.0 & 41.0 & 32.7
& 32.2 & 29.5 & 31.6 \\

Qwen3.5-Omni-Plus
& --
& 56.1 & 49.8 & 72.0 & 39.3 & 58.8
& 46.5 & 47.7 & 53.6 \\

Gemini-3.1-Pro
& --
& 56.4 & 56.3 & 72.0 & 34.4 & 60.8
& 49.6 & 45.6 & 55.5 \\

\midrule

\multicolumn{10}{c}{\textit{Trained Agentic \& Memory Methods}} \\

VideoChat-Flash$_{\scriptscriptstyle +\mathrm{ASR}}$
& 7B
& 42.4 & 40.8 & 50.0 & 39.3 & 45.6
& 36.4 & 39.6 &  42.2 \\

Flash-VStream$_{\scriptscriptstyle +\mathrm{ASR}}$
& 7B
& 35.2 & 33.8 & 56.0 & 36.1 & 39.6
& 31.4 & 28.9 & 35.7 \\

M3-Agent
& 7B/32B
& 34.9 & 31.5 & 34.0 & 41.0 & 36.5
& 31.8 & 26.8 & 34.3 \\

OmniAgent
& 7B
& 35.4 & 32.3 & 54.0 & 29.5 & 36.9
& 31.0 & 38.9 & 34.7 \\

\midrule

\multicolumn{10}{c}{\textit{Training-Free RAG \& Memory Methods}} \\

Video-RAG
& --
& 54.0 & 51.0 & 72.0 & 42.6 & 59.0 
& 43.8 & 44.3 & 52.4 \\

VideoARM
& --
& 38.3 & 36.3 & 58.0 & 52.5 & 41.5
& 37.6 & 38.3 & 38.9\\

HippoMM
& --
& 40.5 & 37.8 & 42.0 & 41.0 & 42.9
& 35.7 & 32.9 & 39.3 \\

WorldMM
& --
& 46.7 & 45.5 & 52.0 & 54.1 & 51.5
& 41.9 & 37.6 & 46.7 \\

\midrule

\rowcolor{oursblue}
\textbf{OmniMemory}
& --
& 60.9 & 54.0 & 76.0
& 60.7 & 64.9
& 50.4 & 51.0 & \textbf{58.9} \\

\bottomrule
\end{tabular}
}

\end{table*}

\subsection{Implementation Details}
\label{sec:implement}
To reflect realistic omnimodal interaction settings, we use Qwen3.5-Omni-Plus~\citep{team2026qwen3} as the backbone of OmniMemory and \texttt{text-embedding-v4}~\citep{zhang2025qwen3} for dense retrieval. For memory construction, we use 30-second clips with an overlap of $\delta=5$ seconds and trigger retrospective processing every $R=10$ clips. We set the episodic retrieval budget to $\Lambda=20$ records and the number of replayed clips to $K=3$. For fair comparison, we also adopt Qwen3.5-Omni-Plus as the backbone for the main pipelines of all training-free RAG and memory baselines, while retaining their specialized components, such as OCR models. All methods requiring ASR use transcripts generated by Qwen3.5-Omni-Plus. We rerun all baselines on the three benchmarks under these settings. Further implementation details are provided in Appendix~\ref{app:baseline}.

\subsection{Main Results}

Tables~\ref{tab:main_results} and~\ref{tab:main_results_vo} show that OmniMemory achieves the highest overall accuracy among the evaluated agentic, retrieval-augmented, and memory-based methods, with base models included as full-video inference references. OmniMemory reaches 56.7\% on M3-Bench-Robot, 71.5\% on M3-Bench-Web, and 58.9\% on VideoOdyssey-AV, outperforming Video-RAG, the strongest baseline in this group, by 2.4, 5.3, and 6.4 percentage points, respectively. The comparisons with training-free baselines use Qwen3.5-Omni-Plus as the backbone of their main pipelines, keeping backbone choice fixed when evaluating the different frameworks.

The improvements extend to non-speech auditory understanding. On VideoOdyssey-AV, OmniMemory achieves 50.4\% on Sound and 51.0\% on Music, exceeding the strongest baseline in each category by 6.6 and 6.7 percentage points, respectively. These gains show that the overall advantage extends to questions involving acoustic information beyond spoken content, an important consideration for memory built from audiovisual experience. Temporal reasoning and general knowledge extraction also benefit. OmniMemory achieves 60.7\% on the Temporal dimension of VideoOdyssey-AV, surpassing the strongest baseline on this dimension by 6.6 percentage points. On general knowledge extraction, it reaches 49.2\% on M3-Bench-Robot and 75.4\% on M3-Bench-Web, improving over the strongest baseline on each benchmark by 14.9 and 10.7 percentage points, respectively.

These gains are consistent with OmniMemory's combination of detailed audiovisual records, cross-clip entity context, and reusable semantic knowledge. By retrieving relevant memories and selectively revisiting source clips, OmniMemory makes both accumulated context and fine-grained perceptual evidence available for reasoning, supporting questions that require auditory detail, temporal integration, or knowledge aggregated across observations.

\subsection{Ablation Studies}

\begin{table*}[t]
\centering

\setlength{\AblRowExtra}{0pt}

\newcommand{\AblHead}[1]{%
  \multirow[c]{2}{*}[-3pt]{#1}%
}

\newcommand{\AblLeftContent}{%
  \footnotesize
  \setlength{\tabcolsep}{2pt}
  \begin{tabular*}{0.38\textwidth}{
    @{\extracolsep{\fill}}ccc ccc@{}
  }
  \toprule
  \multicolumn{3}{c}{\textbf{Memory Component}}
  & \AblHead{\shortstack{\textbf{M3-}\\\textbf{Robot}}}
  & \AblHead{\shortstack{\textbf{M3-}\\\textbf{Web}}}
  & \AblHead{\shortstack{\textbf{VO-}\\\textbf{AV}}} \\
  \cmidrule(lr){1-3}
  Episodic & Core & Native & & & \\
  \midrule
  \noalign{\vskip 0.5\AblRowExtra}
  \ding{51} &           &
  & 45.2 & 65.2 & 55.6 \\[\AblRowExtra]
            & \ding{51} &
  & 16.6 & 28.0 & 37.6 \\[\AblRowExtra]
            &           & \ding{51}
  & 42.4 & 54.8 & 49.9 \\[\AblRowExtra]
  \ding{51} & \ding{51} &
  & 45.5 & 66.0 & 57.0 \\[\AblRowExtra]
  \ding{51} &           & \ding{51}
  & 55.2 & 70.3 & 56.9 \\[\AblRowExtra]
            & \ding{51} & \ding{51}
  & 44.6 & 57.5 & 48.9 \\[\AblRowExtra]
  \ding{51} & \ding{51} & \ding{51}
  & \textbf{56.7} & \textbf{71.5}
  & \textbf{58.9} \\[0.5\AblRowExtra]
  \bottomrule
  \end{tabular*}%
}

\sbox{\AblRightBox}{%
  \footnotesize
  \setlength{\tabcolsep}{2pt}
  \begin{tabular*}{0.57\textwidth}{
    @{\extracolsep{\fill}}l cc cccc@{}
  }
  \toprule
  \AblHead{\textbf{Variants}}
  & \AblHead{\shortstack{\textbf{M3-}\\\textbf{Robot}}}
  & \AblHead{\shortstack{\textbf{M3-}\\\textbf{Web}}}
  & \multicolumn{4}{c}{\textbf{VideoOdyssey-AV}} \\
  \cmidrule(lr){4-7}
  & & & Speech & Sound & Music & All \\
  \midrule
  \multicolumn{7}{l}{
    \textit{\textbf{Input Modalities}}
  } \\
  Visual only  & 36.7 & 50.3 & 46.3 & 40.7 & 40.3 & 43.1 \\
  Audio only   & 50.4 & 64.9 & 58.7 & 47.7 & 46.3 & 53.0 \\
  \midrule
  \multicolumn{7}{l}{
    \textit{\textbf{Memory Mechanism}}
  } \\
  w/o P\&A fields
  & 54.2 & 68.9 & 63.7 & 45.3 & 43.0 & 55.2 \\
  w/o audit
  & 52.8 & 70.8 & 63.9 & 48.8 & 47.7 & 57.3 \\
  \midrule
  \multicolumn{7}{l}{
    \textit{\textbf{Retrieval Strategies}}
  } \\
  BM25 search
  & 53.8 & 70.5 & 63.0 & 45.3 & \textbf{55.0} & 57.3 \\
  embedding search
  & 54.6 & \textbf{71.6} & 60.4 & 50.0 & 46.3 & 55.5 \\
  \midrule
  \textbf{OmniMemory}
  & \textbf{56.7} & 71.5
  & \textbf{64.9} & \textbf{50.4}
  & 51.0 & \textbf{58.9} \\
  \bottomrule
  \end{tabular*}%
}

\sbox{\AblLeftBox}{\AblLeftContent}
\setlength{\AblRowExtra}{%
  \dimexpr
    \ht\AblRightBox+\dp\AblRightBox
    -\ht\AblLeftBox-\dp\AblLeftBox
  \relax
}
\divide\AblRowExtra by 7
\sbox{\AblLeftBox}{\AblLeftContent}

\caption{\textbf{OmniMemory ablations} (ACC, \%): memory components (left); input modalities, memory mechanisms, and retrieval strategies (right). P\&A: paralinguistic and acoustic fields.}
\label{tab:ablations}

\par\vspace{6pt}\nointerlineskip
\noindent
\usebox{\AblLeftBox}%
\hfill
\usebox{\AblRightBox}

\end{table*}

We examine memory components, input modalities, memory mechanisms, and retrieval strategies in Table~\ref{tab:ablations}.
\textbf{(1) Memory components.} Removing any component from the full system reduces overall accuracy across all three benchmarks, with the largest drops caused by removing Episodic Memory. Compared with Episodic Memory alone, adding Core or Native Memory further improves performance, supporting the value of consolidated knowledge and direct access to source audiovisual evidence. Combining all three achieves the best results.
\textbf{(2) Input modalities.} We restrict the available input modalities during memory construction and native replay. Full audiovisual input consistently outperforms both visual-only and audio-only variants. These results support jointly preserving visual and auditory evidence in reusable memory for long-horizon interaction, where future questions may depend on different aspects of earlier experiences.
\textbf{(3) Memory mechanisms.} Compared with the full system, removing paralinguistic and acoustic (P\&A) fields reduces Sound and Music accuracy on VideoOdyssey-AV by 5.0 and 8.0 percentage points, respectively, highlighting the importance of preserving auditory information beyond speech transcripts. Disabling auditing reduces overall accuracy on M3-Bench-Robot by 3.9 points. This benchmark includes many questions about people and their interactions, for which consistent entity information and speaker attribution across clips are important. The result supports retrospective auditing for maintaining reliable memories about people over time.
\textbf{(4) Retrieval strategies.} We compare hybrid retrieval for Episodic Memory with BM25-only and embedding-only search. Compared with either strategy alone, hybrid retrieval provides more consistently strong overall performance across benchmarks, suggesting better generalization through the combination of lexical and semantic matching. \textbf{Overall}, these ablations support OmniMemory's integrated design for preserving, refining, and retrieving audiovisual evidence for long-horizon reasoning.

\subsection{Efficiency Analysis}

\begin{figure}[t]
    \centering
    \includegraphics[width=\linewidth]{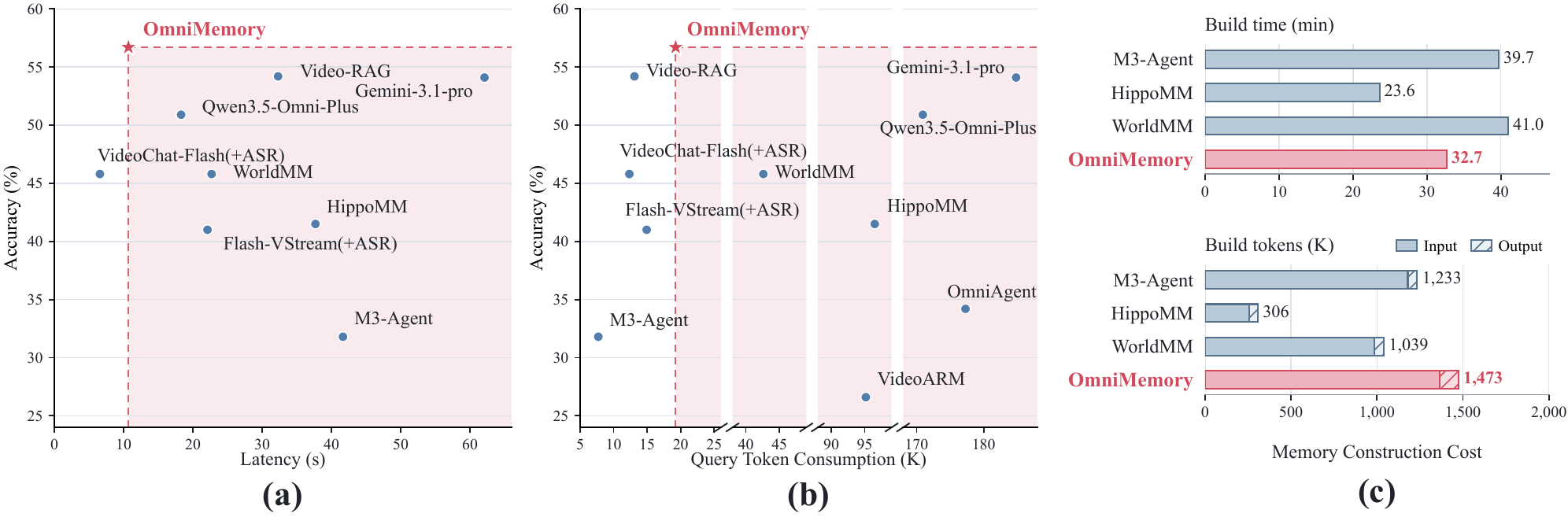}
    \par\vspace{-6pt}

    \stepcounter{footnote}
    \setcounter{asrfootnote}{\value{footnote}}

    \caption[Efficiency comparison on M3-Bench-Robot]{%
\textbf{Efficiency comparison of OmniMemory and baselines on M3-Bench-Robot.}
\textbf{(a) Accuracy versus query latency}, measured from query submission to final response completion.%
\protect\footnotemark[\value{asrfootnote}]
\textbf{(b) Accuracy versus query token consumption.}
In (a,b), the red star marks OmniMemory, and shaded regions indicate lower accuracy and higher latency or token consumption.
\textbf{(c) Memory construction overhead for memory-based methods}, showing construction time (top) and token consumption (bottom), with input and output tokens distinguished.
K denotes thousands of tokens.}
    \label{fig:cost}
    \vspace{-6pt}
\end{figure}

\footnotetext[\value{asrfootnote}]{%
Query latency excludes ASR time for VideoChat-Flash (+ASR) and Flash-VStream (+ASR).}

Figure~\ref{fig:cost} evaluates OmniMemory's accuracy--efficiency trade-off on M3-Bench-Robot, considering both online query costs and memory construction overhead. Query latency and token consumption are averaged per question, while construction time and token consumption are averaged per video.
\textbf{(1) Query efficiency.} Figure~\ref{fig:cost}(a,b) shows that OmniMemory achieves the highest accuracy among the compared agentic, RAG, and memory methods while maintaining low query latency and moderate token consumption. Some baselines offer faster responses or consume fewer query tokens, but achieve lower accuracy. OmniMemory controls query costs by answering from retrieved textual memories when sufficient and selectively invoking more token-intensive audiovisual replay when additional perceptual evidence is needed. This routing strategy supports efficient reuse of stored knowledge while retaining access to fine-grained audiovisual details.
\textbf{(2) Memory construction.} Figure~\ref{fig:cost}(c) shows that OmniMemory builds memory faster than WorldMM and M3-Agent. Although construction consumes more tokens than in WorldMM and HippoMM, OmniMemory achieves substantially higher accuracy with far fewer query tokens and markedly lower query latency than both methods. These results reflect a trade-off between greater token expenditure during memory construction and more accurate, efficient subsequent queries. For potentially unbounded interaction histories and repeated queries, the constructed memories can be reused across interactions, allowing construction costs to be amortized through repeated access.

\section{Conclusion}

We presented OmniMemory, a training-free memory framework designed for long-horizon, repeated interactions. Through a unified omnimodal model, we jointly capture visual observations, speech with associated paralinguistic cues, environmental sounds, and music. We organize these experiences into complementary Episodic, Core, and Native Memory, coordinated through progressive construction, retrospective consolidation and auditing, and query-aware routing. This design maintains contextual records across clips, consolidates reusable knowledge, refines inconsistent observations, and selectively revisits source audiovisual evidence when textual memories are insufficient. Evaluations on M3-Bench-Robot, M3-Bench-Web, and VideoOdyssey-AV demonstrate the highest overall accuracy among the evaluated methods. Ablations support the complementary roles of the three memory components and the value of auditory information beyond transcripts, while efficiency analysis shows a favorable trade-off among accuracy, query costs, and upfront construction overhead. These findings highlight the value of combining reusable audiovisual memories with selective access to source evidence for repeated reasoning over an expanding interaction history.

\subsection*{AI Use Statement}

The authors designed the algorithmic framework of OmniMemory and implemented the method. Generative AI tools were subsequently used to assist in reviewing the existing framework and implementation, identifying and correcting errors, and making refinements. The authors evaluated the AI-assisted changes, decided which changes to incorporate, and reviewed and tested the resulting implementation.

The manuscript was drafted by the authors. Generative AI tools were used to refine the draft's wording, organization, and technical presentation, and to improve grammar, clarity, and readability. The authors reviewed and revised the AI-assisted edits to ensure consistency with their intended meaning, the implemented method, and the reported experimental results.

Generative AI tools were not used to formulate the research premises or hypotheses, which were established by the authors. The authors made all final scientific decisions regarding the method, experiments, and conclusions. We take full responsibility for the final content of this work, including its methods, analyses, results, claims, and AI-assisted materials.

\subsection*{Ethics Statement}

All experiments in this work are conducted on publicly available
benchmark datasets: M3-Bench-Robot, M3-Bench-Web, and VideoOdyssey-AV.
We use their existing audiovisual recordings and annotations to
evaluate memory construction and question answering.
We acknowledge the original dataset creators and refer readers
to the respective dataset publications for details on data
collection and annotation.

\subsection*{Reproducibility Statement}

To facilitate reproducibility, we provide a code repository
linked at the end of the abstract. Section~\ref{sec:method} describes the complete
algorithmic pipeline, including progressive memory construction,
retrospective consolidation and auditing, and query-aware memory
routing. Section~\ref{sec:implement} specifies the implementation details and
parameter settings used in our experiments.

\bibliography{iclr2027_conference}
\bibliographystyle{iclr2027_conference}

\appendix
\section{Limitations and Future Work}

OmniMemory is designed for unbounded audiovisual streams, but maintaining consistent person identities over an expanding history remains challenging, particularly without a dedicated face recognition module. Our global roster and cross-clip auditing largely mitigate identity drift: the roster maintains persistent identity references across clips, while auditing uses accumulated evidence to correct inconsistent attributions and revise earlier assignments. These mechanisms provide substantial robustness to local identification errors, although ambiguous observations can still lead to identity confusion over prolonged interactions.

Directly incorporating face recognition would not fully resolve this limitation. Back-facing views, partial profiles, and occlusions can make facial evidence unavailable or unreliable, and treating uncertain matches as definitive may introduce incorrect identity merges or splits that propagate through memory. Future work will develop more reliable person alignment that selectively incorporates facial cues alongside appearance, voice, and temporal context. This mechanism will explicitly account for uncertainty and work with the existing roster and auditing processes to defer or revise ambiguous identity assignments.

\section{Datasets}
\label{app:datasets}
\subsection{M3-Bench-Robot}

\paragraph{Dataset construction and statistics.}
M3-Bench-Robot~\citep{long2026seeing} evaluates memory-based reasoning in everyday service-robot scenarios. It contains 100 videos and 1,276 manually annotated, open-ended question--answer pairs, with an average video duration of 2,039.9 seconds (approximately 34.0 minutes). The recordings cover seven indoor scenarios: living rooms, kitchens, bedrooms, studies, offices, meeting rooms, and gyms. These scenarios involve interactions through which an agent can observe people's preferences and relationships, track objects and events, and acquire knowledge about its environment.

The videos were produced from manually designed scripts containing sequences of events and questions linked to earlier reference events. A human actor playing the robot wore a head-mounted camera to capture the simulated robot's first-person audiovisual observations. The collection involved 67 actors across 51 locations. Audio was recorded by the head-mounted device, with supplementary voice recordings collected using individual lapel microphones.

After filming, annotators checked the scripted questions against the recorded content, retained or revised applicable questions, discarded unsuitable ones, and added further questions. 

\paragraph{Temporal evaluation protocol.}
For every M3-Bench-Robot question, we truncate the video at its annotated timestamp and evaluate OmniMemory using the memory state available at that point. Memory construction, auditing, consolidation, and native replay use only preceding observations. All baselines follow the same cutoff for preprocessing, memory construction, and inference. Accordingly, ``full-video'' base-model inputs on this dataset are sampled only from the permitted prefix. All reported results, including ablations, follow this protocol to prevent future-information leakage.

\paragraph{Question types.}
M3-Bench-Robot and M3-Bench-Web share five capability categories defined by the original benchmark~\citep{long2026seeing}. A question may receive multiple labels, reflecting the combination of capabilities needed to answer it.
\begin{itemize}
    \item \textbf{Multi-evidence Reasoning (ME).}
    These questions require collecting and aggregating multiple pieces of information distributed across a video. The emphasis is on combining observations to support a conclusion, such as recalling attributes of several objects or events and comparing them.

    \item \textbf{Multi-hop Reasoning (MH).}
    These questions require step-by-step reasoning across different video segments. For example, answering a question about what happened after a particular visit requires first identifying that visit and then following subsequent events. This category assesses the ability to connect observations through a sequence of reasoning steps.

    \item \textbf{Cross-modal Reasoning (CM).}
    These questions require integrating evidence from different modalities, particularly visual content and spoken language. For example, determining which folder should contain confidential documents requires associating a spoken instruction with the color of the folder shown on screen.

    \item \textbf{Person Understanding (PU).}
    These questions assess reasoning about people's identities, emotions, personalities, abilities, and relationships. Answers may require integrating behavior and interactions across multiple scenes, such as inferring a person's cooking ability from their observed performance.

    \item \textbf{General Knowledge Extraction (GK).}
    These questions assess whether an agent can derive general knowledge from specific experiences shown in the video. For example, observations of groceries being placed on different refrigerator shelves can support an inference about storage rules. The target knowledge must be grounded in the observed events.
\end{itemize}

\subsection{M3-Bench-Web}

\paragraph{Dataset construction and statistics.}
M3-Bench-Web~\citep{long2026seeing} extends the benchmark to a broader range of audiovisual content collected from YouTube. It contains 920 videos and 3,214 manually annotated, open-ended question--answer pairs. The average video duration is 1,630.7 seconds (approximately 27.2 minutes). The collection spans 46 video types, covering documentaries, exploration, interviews, reviews, street interactions, tutorials, variety shows, and vlogs.

Video collection follows a question-driven process: annotators select videos whose narratives and entity relationships support questions about memory and reasoning. A reference category list guides collection to promote diversity and avoid overrepresenting content that is easy to annotate. The annotator who selects a video also creates its associated question--answer pairs. Annotations undergo staged quality control, including trial tasks, sampled review by the dataset authors, feedback, and revision.

\paragraph{Question types and annotation requirements.}
M3-Bench-Web uses the same five capability labels: Multi-evidence Reasoning, Multi-hop Reasoning, Cross-modal Reasoning, Person Understanding, and General Knowledge Extraction. These capabilities are evaluated across the broader web-video scenarios. Examples in the original paper include comparing the starting prices of several collectibles, identifying the next shop visited after a specified stop, and inferring a person's cooking ability from multiple scenes. These examples illustrate evidence aggregation, sequential reasoning, and person understanding, respectively.

All questions are posed at the end of the video. The annotation guidelines require specific questions with objective, unambiguous answers supported by video evidence. They emphasize character attributes and video-grounded commonsense reasoning, while discouraging questions answerable solely from external knowledge, direct matching of spoken lines, or an isolated brief moment. The guidelines require the relevant context to span more than 10 seconds and include questions that depend on visual information. As in M3-Bench-Robot, individual questions may carry multiple capability labels.

\subsection{VideoOdyssey-AV}

\paragraph{Dataset construction and statistics.}
VideoOdyssey-AV is the audiovisual subset of VideoOdyssey~\citep{he2026videoodyssey}, designed to evaluate long-context understanding that requires integrating visual and auditory information. It contains 100 synchronized audiovisual videos collected from YouTube, spanning 11 domains and 54 subcategories. The collection covers diverse content, including documentaries, movies, television programs, cartoons, sports, games, tutorials, daily-life recordings, and egocentric and surveillance footage. Videos range from 60 to 255 minutes in duration, with an average of 109 minutes. The collection criteria require a minimum resolution of 720p, dynamic visual scenes, and rich audio content.

The final subset contains 1,062 human-annotated multiple-choice questions, each with one correct answer and three plausible distractors. Annotators could repeatedly inspect videos and navigate their timelines to construct questions emphasizing long-context dependencies and joint audiovisual evidence. Quality control combined automated filtering with expert review. Specifically, Gemini-2.5-Pro and Qwen3-Omni were used to identify questions answerable from video alone or audio alone, and human experts subsequently checked the remaining questions for modality dependence, clarity, and answer validity. This process removed 79 questions from the initial 1,141 candidates.

\paragraph{Temporal scope and audio coverage.}
Each question is annotated with a \emph{continuous certificate length} (CCL), defined as the duration of video that a human must continuously watch to establish its answer. This measures the temporal extent of the required evidence rather than the duration of the complete source video. The average CCL for VideoOdyssey-AV is 12.8 minutes, with questions covering evidence durations from seconds to more than an hour. The benchmark also characterizes questions along three audio categories: \textit{Speech}, \textit{Sound}, and \textit{Music}, covering spoken information, non-speech acoustic events, and musical content, respectively. These categories provide an additional view of auditory coverage alongside the question types described below.

\paragraph{Question types.}
VideoOdyssey-AV covers 18 question types organized under four capability dimensions: \textit{Perception}, \textit{Cognition}, \textit{Summarization}, and \textit{Temporal Grounding}. The following descriptions follow the original task definitions~\citep{he2026videoodyssey}. All types, including Captioning and Summarization, are evaluated through multiple-choice questions.

\textbf{Perception} comprises nine question types that assess the recognition and retrieval of observable audiovisual information:
\begin{itemize}
    \item \textbf{Counting (Count).}
    Counts occurrences of specified entities or activities using audiovisual cues. Questions may require tracking repeated participation by a particular person, combining identity recognition with the accumulation of occurrences over time.

    \item \textbf{Object Recognition (ObRec).}
    Identifies or classifies entities, including people, from audiovisual context. For example, answering may require identifying the student who approaches a teacher by connecting the visible interaction with spoken information.

    \item \textbf{Action Recognition (AcRec).}
    Recognizes actions performed by people or other entities. Questions require resolving the relevant actor and occasion before identifying the action, such as what a student does upon first leaving their seat.

    \item \textbf{Visual Attribute Recognition (VAR).}
    Identifies visual properties of people, objects, or scenes, with auditory information helping specify the target or context. For example, a question may ask about the clothing color of a person referenced during a particular conversation.

    \item \textbf{Optical Character Recognition (OCR).}
    Recognizes text appearing in the video and connects it to the relevant audiovisual context. This can involve identifying a displayed place name associated with a location discussed in speech.

    \item \textbf{Acoustic Event Recognition (AER).}
    Identifies and classifies sound events in their visual context. Questions may ask which animal sound occurs, or does not occur, during a sequence delimited by visible events.

    \item \textbf{Acoustic Attribute Recognition (AAR).}
    Recognizes acoustic properties of sounds or music, such as tempo and loudness. This includes comparing background music across visually distinct scenes.

    \item \textbf{Speech Fact Retrieval (SFR).}
    Retrieves facts explicitly stated in speech, while using visual context to identify the relevant speaker, event, or utterance. The central requirement is accurate recovery of spoken information and its association with the correct context.

    \item \textbf{Captioning (Cap).}
    Selects a detailed description of observable audiovisual content, including actions, speech, environmental sounds, and scene dynamics. Correct answers must preserve the relationships among these observations within the relevant interval.
\end{itemize}

\textbf{Cognition} comprises seven question types that require inference or relational reasoning over audiovisual observations:
\begin{itemize}
    \item \textbf{Causal Reasoning (CaRea).}
    Infers the causes or consequences of an event from audiovisual evidence. For example, answering may require determining which sound triggers a character's visible reaction.

    \item \textbf{Emotional Reasoning (EmRea).}
    Infers emotional states, their causes or evolution, or the atmosphere of a scene. Relevant evidence can include musical cues, such as whether background music conveys tension or relaxation during a conversation.

    \item \textbf{Intentional Reasoning (InRea).}
    Infers the purposes or motivations behind a person's actions. Questions require interpreting behavior together with dialogue and surrounding events to determine what the person intends to achieve.

    \item \textbf{Object Reasoning (ObRea).}
    Infers which entity satisfies a condition, or reasons about an entity's function, attributes, or relationships. For example, identifying the most active student requires integrating comments and observed behavior across a classroom sequence.

    \item \textbf{Speech Content Reasoning (SCR).}
    Infers information that is implicit rather than explicitly stated in speech. Questions require interpreting dialogue in its visual and situational context to recover implications or explain interactions.

    \item \textbf{Spatial Reasoning (SpRea).}
    Reasons about the spatial locations and relative positions of entities using audiovisual context. Answering requires identifying the relevant moment and participants before resolving their spatial relationship.

    \item \textbf{Temporal Ordering (Order).}
    Arranges multiple events or entity appearances in chronological order. This tests temporal tracking and comparison across observations, such as ordering participants by their last appearance.
\end{itemize}

\textbf{Summarization} contains \textbf{Summarization (Sum)}, which assesses high-level understanding of audiovisual content. Questions ask for the central topic or meaning of a relevant interaction or sequence, requiring abstraction over individual observations. For example, a question may ask for the topic of a visually identified participant's spoken question.

\textbf{Temporal Grounding} contains \textbf{Temporal Grounding (TeGro)}, which assesses the localization of specified audiovisual events in time. Questions require selecting the appropriate timestamps or intervals, such as the first and last appearances of a particular person, thereby testing the association between event identity and temporal evidence.

\section{Baseline and Implementation Details}
\label{app:baseline}

\paragraph{Base models.}
We evaluate four base models: Qwen2.5-VL-7B, Qwen2.5-Omni-7B, Qwen3.5-Omni-Plus, and Gemini-3.1-Pro~\citep{bai2025qwen25vltechnicalreport,xu2025qwen25omnitechnicalreport,team2026qwen3,google2026gemini31pro}. All follow a full-video inference setting, where each question is answered directly from inputs sampled across the source video at query time. Repeatedly processing these inputs incurs substantial token costs and does not scale to unbounded video streams; we include these models as references for performance on the finite benchmark videos. Under the 32K context budget used for the 7B models, we uniformly sample 64 frames for Qwen2.5-VL-7B and supplement them with ASR transcripts generated by Qwen3.5-Omni-Plus. For Qwen2.5-Omni-7B, we uniformly select 30 audiovisual windows of 10 seconds each, retaining their audio and sampling 64 frames across the resulting 300-second input. VideoOdyssey-AV requires additional sampling because its videos exceed the one-hour audiovisual input limit of Qwen3.5-Omni-Plus. We therefore uniformly select 360 windows of 10 seconds each, yielding one hour of audiovisual content, and sample 768 frames from these windows. We use the same sampling configuration for Gemini-3.1-Pro.

\paragraph{VideoChat-Flash.}
We use VideoChat-Flash as a trained long-video understanding baseline~\citep{li2026videochat}. Its Hierarchical video token Compression (HiCo) combines clip-level compression, which aggregates spatiotemporal information and merges similar visual tokens, with video-level compression, which progressively drops visual tokens within the language model. Together with multi-stage short-to-long training, this design reduces the computational cost of processing long video sequences while retaining relevant visual information. In our experiments, we evaluate the 7B model and supplement its video inputs with speech transcripts generated by Qwen3.5-Omni-Plus. These transcripts provide spoken content as textual context for question answering, yielding the VideoChat-Flash$_{+\mathrm{ASR}}$ baseline.

\paragraph{Flash-VStream.}
We use Flash-VStream as a trained baseline for streaming video understanding~\citep{zhang2024flash}. Its Spatial-Temporal-Abstract-Retrieved (STAR) memory combines recent spatial details, clustered temporal context, semantic summaries, and representative frame features to maintain compact visual context. The method separates continuous frame processing from question answering: a frame handler updates the memory as new frames arrive, while an asynchronous question handler accesses the stored features for response generation. In our experiments, we evaluate the 7B model and provide speech transcripts generated by Qwen3.5-Omni-Plus as additional textual context, yielding the Flash-VStream$_{+\mathrm{ASR}}$ baseline.

\paragraph{M3-Agent.}
We use M3-Agent as a trained multimodal agent with long-term memory~\citep{long2026seeing}. Its memorization module constructs episodic and semantic memories in an entity-centric multimodal graph, linking observations and knowledge to persistent face and voice identities. Native audiovisual understanding is complemented by separate ASR, speaker diarization, and speaker verification components. A control policy trained through reinforcement learning performs multi-turn reasoning and iterative memory retrieval before generating an answer. In our experiments, we evaluate its 7B memorization model and 32B control model, based on Qwen2.5-Omni and Qwen3, respectively, and use Qwen3.5-Omni-Plus to generate the ASR transcripts.

\paragraph{OmniAgent.}
We use OmniAgent as a trained baseline for active audiovisual understanding~\citep{xing2026native}. It follows an Observation--Thought--Action cycle, selectively requesting frames, audio segments, or audiovisual clips according to the question and accumulated evidence. Observations are distilled into textual memory retained across reasoning turns, while processed media are removed from the active context. The agent undergoes supervised fine-tuning followed by reinforcement learning to coordinate perception, reasoning, and action selection. In our experiments, we evaluate its 7B model based on Qwen2.5-Omni, which directly interprets the requested audiovisual evidence and generates answers through iterative interactions.

\paragraph{Video-RAG.}
We use Video-RAG as a training-free baseline for retrieval-augmented long-video comprehension~\citep{luo2025video}. The method decomposes each question into retrieval requests and gathers relevant auxiliary text from ASR, OCR, and object detection through a single-turn retrieval pipeline. The selected evidence is organized temporally and supplied alongside sampled video frames and the original question for answer generation. In our implementation, we use Qwen3.5-Omni-Plus for query analysis, answer generation, and ASR transcription, while retaining specialized visual components for OCR and object detection. The retrieved auxiliary text complements the visual input within this unified response model.

\paragraph{VideoARM.}
We use VideoARM as a training-free baseline for agentic long-video understanding~\citep{yin2026videoarm}. Its controller follows an observe--think--act--memorize loop, invoking tools for temporal localization, scene inspection, clip analysis, and speech transcription to explore videos from coarse context to fine-grained details. The framework maintains hierarchical memory comprising Sensory Memory for visual observations, Result Memory for tool outputs, and Working Memory for reasoning traces and tool-use intentions. These memories guide subsequent evidence collection and answer generation. In our implementation, we use Qwen3.5-Omni-Plus for the controller, visual analysis modules, and ASR transcription within the VideoARM framework.

\paragraph{HippoMM.}
We use HippoMM as a training-free baseline for memory-based video understanding~\citep{lin2026hippomm}. It segments videos into episodes and consolidates them into semantic summaries associated with multimodal features and temporal information. Its hierarchical retrieval first searches these summaries; when the evidence is insufficient, detailed recall identifies relevant seed segments through feature or semantic search and expands temporal windows to gather additional context. Speech content is incorporated through ASR transcripts. In our implementation, we use Qwen3.5-Omni-Plus for visual description, memory summarization, ASR transcription, and answer generation, while retaining HippoMM's segmentation and hierarchical retrieval mechanisms.

\paragraph{WorldMM.}
We use WorldMM as a training-free baseline for long-video reasoning with multimodal memory~\citep{yeo2026worldmm}. It maintains episodic memory indexing events at multiple temporal scales, semantic memory accumulating high-level knowledge, and visual memory linking segment features to source frames for detailed inspection. An adaptive retrieval agent iteratively selects memory sources and temporal granularities according to the question and accumulated evidence. In our implementation, we use Qwen3.5-Omni-Plus for memory construction, retrieval planning, and answer generation. Speech information is incorporated through ASR transcripts generated by the same model.

\paragraph{OmniMemory working-set budgets.}
Each audit uses a uniform sample of accumulated dialogue, capped at approximately 500 lines, together with at most 40 active entities. A sliding-window mode can instead restrict the dialogue pool to recent clips. The query planner receives at most 80 Core Memory keys and 40 entities. Entity and key working sets are maintained using a weighted combination of activity and recency, with lower-ranked entries evicted from the active context as new entries arrive. These limits apply to the working context rather than the stored episodic history. Identity assignments already propagated into stored records persist after entities leave the active roster. Audit and planning use bounded contexts as external memory grows.

\section{Additional Experimental Results and Analysis}

\subsection{Effect of ASR Transcripts on Vision--Language Methods}

\begin{table*}[t]
\centering
\caption{\textbf{Performance Comparison of VL Methods With and Without ASR on M3-Bench-Robot and M3-Bench-Web.} The subscript $_{+\mathrm{ASR}}$ indicates that speech transcripts generated by Qwen3.5-Omni-Plus are provided as additional input. }
\label{tab:asr_m3}
\resizebox{\textwidth}{!}{
\begin{tabular}{l c cccccc cccccc}
\toprule
\multirow{2}{*}{\textbf{Method}}
&
& \multicolumn{6}{c}{\textbf{M3-Bench-Robot}}
& \multicolumn{6}{c}{\textbf{M3-Bench-Web}} \\

\cmidrule(lr){3-8}
\cmidrule(lr){9-14}

&
& ME & MH & CM & PU & GK & \textbf{All}
& ME & MH & CM & PU & GK & \textbf{All} \\

\midrule

\multicolumn{14}{c}{\textit{VL Methods w/o ASR}} \\

Qwen2.5-VL-7B
& 7B
& 27.7 & 28.2 & 25.8 & 35.0 & 21.4 & \cellcolor{gray!12}26.9
& 34.7 & 18.3 & 31.4 & 43.9 & 24.0 & \cellcolor{gray!12}31.2 \\

VideoChat-Flash
& 7B
& 32.8 & 34.1 & 30.7 & 44.0 & 18.3 & \cellcolor{gray!12}31.1
& 35.4 & 22.3 & 34.8 & 48.7 & 23.7 & \cellcolor{gray!12}33.7 \\

Flash-VStream
& 7B
& 27.6 & 25.9 & 23.3 & 35.2 & 15.9 & \cellcolor{gray!12}25.5
& 29.0 & 12.8 & 26.1 & 40.4 & 18.3 & \cellcolor{gray!12}26.8 \\

\midrule

\multicolumn{14}{c}{\textit{VL methods w/ ASR}} \\

Qwen2.5-VL-7B$_{\scriptscriptstyle +\mathrm{ASR}}$
& 7B
&  44.7 & 43.5 & 40.3 & 59.5 & 30.6 & \cellcolor{gray!12}44.7
& 52.1 & 43.7 & 44.6 & 63.3 & 57.1 & \cellcolor{gray!12}54.5 \\

VideoChat-Flash$_{\scriptscriptstyle +\mathrm{ASR}}$
& 7B
& 47.6 & 45.9 & 45.4 & 63.5 & 28.1 & \cellcolor{gray!12}45.8
& 51.9 & 44.6 & 49.6 & 63.4 & 55.4 & \cellcolor{gray!12}54.6 \\

Flash-VStream$_{\scriptscriptstyle +\mathrm{ASR}}$
& 7B
& 42.5 & 40.0 & 41.0 & 54.4 & 26.9 & \cellcolor{gray!12}41.0
& 45.2 & 34.9 & 39.1 & 54.7 & 47.9 & \cellcolor{gray!12}46.7 \\

\bottomrule
\end{tabular}
}
\end{table*}

\begin{table*}[t]
\centering
\caption{\textbf{Performance Comparison of VL Methods With and Without ASR on VideoOdyssey-AV.} The subscript $_{+\mathrm{ASR}}$ indicates that speech transcripts generated by Qwen3.5-Omni-Plus are provided as additional input.}
\label{tab:asr_vo}
\resizebox{\textwidth}{!}{
\begin{tabular}{l c cccc ccc c}
\toprule

\multirow{2}{*}{\textbf{Method}}
&
& \multicolumn{4}{c}{\textbf{Capability}}
& \multicolumn{3}{c}{\textbf{Audio Type}}
& \multirow{2}{*}{\textbf{All}} \\

\cmidrule(lr){3-6}
\cmidrule(lr){7-9}

&
& Perception
& Cognition
& Summ.
& Temporal
& Speech
& Sound
& Music
& \\

\midrule

\multicolumn{10}{c}{\textit{VL Methods w/o ASR}} \\

Qwen2.5-VL-7B
& 7B
& 27.3 & 30.3 & 32.0 & 39.3 & 29.6
& 26.7 & 28.9 & \cellcolor{gray!12}28.7 \\

VideoChat-Flash
& 7B
& 30.2 & 29.8 & 36.0 & 39.3 & 30.6
& 31.4 & 31.5 & \cellcolor{gray!12}30.7 \\

Flash-VStream
& 7B
& 25.1 & 25.3 & 32.0 & 36.1 & 28.0
& 22.1 & 20.1 & \cellcolor{gray!12}25.8 \\

\midrule

\multicolumn{10}{c}{\textit{VL Methods w/ ASR}} \\

Qwen2.5-VL-7B$_{\scriptscriptstyle +\mathrm{ASR}}$
& 7B
& 34.2 & 34.8 & 44.0 & 31.1 & 38.8
& 27.9 & 24.8 & \cellcolor{gray!12}34.3 \\

VideoChat-Flash$_{\scriptscriptstyle +\mathrm{ASR}}$
& 7B
& 42.4 & 40.8 & 50.0 & 39.3 & 45.6
& 36.4 & 39.6 & \cellcolor{gray!12}42.2 \\

Flash-VStream$_{\scriptscriptstyle +\mathrm{ASR}}$
& 7B
& 35.2 & 33.8 & 56.0 & 36.1 & 39.6
& 31.4 & 28.9 & \cellcolor{gray!12}35.7 \\

\bottomrule
\end{tabular}
}
\end{table*}

We examine the contribution of speech information by comparing Qwen2.5-VL-7B, VideoChat-Flash, and Flash-VStream with and without full-video ASR transcripts generated by Qwen3.5-Omni-Plus. Tables~\ref{tab:asr_m3} and~\ref{tab:asr_vo} report the results. Without ASR, all three methods, including both the VL base model and the trained video models, achieve lower overall accuracy than Qwen2.5-Omni-7B on all three benchmarks, as reported in Tables~\ref{tab:main_results} and~\ref{tab:main_results_vo}.

Adding ASR improves overall accuracy in all nine method--benchmark comparisons, with gains ranging from 5.6 to 23.3 percentage points. These improvements highlight the value of spoken information alongside visual observations, consistent with the audiovisual focus of these benchmarks. The ASR-augmented variants also surpass Qwen2.5-Omni-7B in overall accuracy. This comparison involves different temporal coverage, however: the VL methods receive transcripts spanning the entire video, whereas Qwen2.5-Omni-7B processes sampled audiovisual windows.

The benefits are not uniform across question categories. On VideoOdyssey-AV, Speech exhibits the largest improvement among the three audio categories for every method, while Qwen2.5-VL-7B shows decreases on Music and Temporal despite its overall gain. Thus, transcript augmentation provides useful evidence but does not consistently improve every aspect of audiovisual understanding. Moreover, all ASR-augmented VL methods remain below OmniMemory in overall accuracy across the three benchmarks, showing that access to full-video speech transcripts alone does not close the performance gap.

\subsection{Accuracy by Question Type on VideoOdyssey-AV}

\begin{table*}[t]
\centering
\caption{\textbf{Question-type results on VideoOdyssey-AV.}
Scores are reported as accuracy (\%).}
\label{tab:vo_question_types}

\tiny
\setlength{\tabcolsep}{2pt}
\renewcommand{\arraystretch}{1.15}

\begin{adjustbox}{max width=\textwidth}
\begin{tabular}{
    @{}l c
    *{9}{c}
    *{7}{c}
    cc
    >{\columncolor{gray!12}}c@{}
}
\toprule
\multirow{2}{*}{\textbf{Method}}
& \multirow{2}{*}{\textbf{Size}}
& \multicolumn{9}{c}{\textbf{Perception}}
& \multicolumn{7}{c}{\textbf{Cognition}}
& &
& \multicolumn{1}{c}{\multirow{2}{*}{\textbf{Overall}}} \\

\cmidrule(lr){3-11}
\cmidrule(lr){12-18}

&
& Count & ObRec & AcRec & VAR & AER & AAR & OCR & SFR & Cap
& CaRea & EmRea & InRea & ObRea & SCR & SpRea & Order
& Sum & TeGro & \multicolumn{1}{c}{} \\

\midrule

\multicolumn{21}{c}{\textit{Base Models (Full-Video References)}} \\

Qwen2.5-VL-7B$_{\scriptscriptstyle +\mathrm{ASR}}$
& 7B
& 23.5 & 34.9 & 23.3 & 34.5 & 25.6 & 26.2 & 31.3 & 46.8 & 48.9
& 43.1 & 35.5 & 28.8 & 32.1 & 40.3 & 25.0 & 38.0
& 44.0 & 31.1 & 34.3 \\

Qwen2.5-Omni-7B
& 7B
& 19.8 & 36.5 & 30.0 & 39.7 & 27.9 & 32.3 & 33.3 & 26.6 & 38.3
& 32.8 & 35.5 & 30.8 & 32.1 & 22.6 & 20.0 & 38.0
& 44.0 & 41.0 & 31.6 \\

Qwen3.5-Omni-Plus
& --
& 37.0 & 49.2 & 48.3 & 62.1 & 46.5 & 50.8 & 47.9 & 69.9 & 83.0
& 60.3 & 61.3 & 57.7 & 42.9 & 62.9 & 30.0 & 30.0
& 72.0 & 39.3 & 53.6 \\

Gemini-3.1-Pro
& --
& 27.2 & 54.0 & 50.0 & 62.1 & 45.3 & 47.7 & 60.4 & 72.8 & 78.7
& 69.0 & 62.9 & 80.8 & 42.9 & 66.1 & 36.7 & 34.0
& 72.0 & 34.4 & 55.5 \\

\midrule

\multicolumn{21}{c}{\textit{Trained Agentic \& Memory Methods}} \\

VideoChat-Flash$_{\scriptscriptstyle +\mathrm{ASR}}$
& 7B
& 37.0 & 41.3 & 35.0 & 39.7 & 26.7 & 36.9 & 37.5 & 55.5 & 59.6
& 44.8 & 46.8 & 46.2 & 33.9 & 56.5 & 26.7 & 28.0
& 50.0 & 39.3 & 42.2 \\

Flash-VStream$_{\scriptscriptstyle +\mathrm{ASR}}$
& 7B
& 28.4 & 27.0 & 21.7 & 39.7 & 23.3 & 27.7 & 33.3 & 52.6 & 40.4
& 43.1 & 33.9 & 25.0 & 28.6 & 45.2 & 25.0 & 34.0
& 56.0 & 36.1 & 35.7 \\

M3-Agent
& 7B/32B
& 27.2 & 33.3 & 23.3 & 37.9 & 31.4 & 35.4 & 27.1 & 43.9 & 42.6
& 34.5 & 24.2 & 36.5 & 28.6 & 37.1 & 33.3 & 26.0
& 34.0 & 41.0 & 34.3 \\

OmniAgent
& 7B
& 24.7 & 33.3 & 30.0 & 34.5 & 25.6 & 38.5 & 37.5 & 42.2 & 51.1
& 36.2 & 40.3 & 38.5 & 26.8 & 33.9 & 31.7 & 16.0
& 54.0 & 29.5 & 34.7 \\

\midrule

\multicolumn{21}{c}{\textit{Training-Free RAG \& Memory Methods}} \\

Video-RAG
& --
& 37.0 & 54.0 & 43.3 & 48.3 & 30.2 & 49.2 & 52.1 & 74.6 & 80.9
& 62.1 & 54.8 & 65.4 & 39.3 & 74.2 & 31.7 & 26.0
& 72.0 & 42.6 & 52.4 \\

VideoARM
& --
& 22.2 & 34.9 & 48.3 & 20.7 & 32.6 & 30.8 & 37.5 & 45.1 & 76.6
& 39.7 & 35.5 & 36.5 & 42.9 & 40.3 & 25.0 & 34.0
& 58.0 & 52.5 & 38.9 \\

HippoMM
& --
& 25.9 & 46.0 & 35.0 & 44.8 & 23.3 & 30.8 & 35.4 & 49.1 & 78.7
& 44.8 & 40.3 & 38.5 & 39.3 & 41.9 & 30.0 & 28.0
& 42.0 & 41.0 & 39.3 \\

WorldMM
& --
& 24.7 & 47.6 & 53.3 & 34.5 & 36.0 & 35.4 & 58.3 & 57.8 & 72.3
& 56.9 & 51.6 & 53.8 & 41.1 & 58.1 & 28.3 & 26.0
& 52.0 & 54.1 & 46.7 \\

\midrule

\rowcolor{oursblue}
\textbf{OmniMemory}
& --
& 34.6 & 61.9 & 55.0 & 65.5 & 46.5 & 44.6 & 56.3 & 82.1 & 83.0
& 69.0 & 58.1 & 76.9 & 42.9 & 72.6 & 28.3 & 28.0
& 76.0 & 60.7 & \textbf{58.9} \\

\bottomrule
\end{tabular}
\end{adjustbox}

\end{table*}

Table~\ref{tab:vo_question_types} reports detailed results across the 18 question types of VideoOdyssey-AV. Among the evaluated agentic, RAG, and memory methods, OmniMemory achieves the best or joint-best accuracy in 12 question types. The largest gains over the strongest competing baseline in each question type occur in Visual Attribute Recognition, Intentional Reasoning, and Acoustic Event Recognition, with improvements of 17.2, 11.5, and 10.5 percentage points, respectively. These advantages span both perception and cognition. On Speech Fact Retrieval and Temporal Grounding, OmniMemory also exceeds the strongest competing baselines by 7.5 and 6.6 percentage points, respectively, demonstrating strong performance in recovering spoken facts and locating relevant events. Leading results on Captioning and Summarization further indicate that these advantages extend to both detailed descriptions and higher-level understanding.

The gains are not uniform across question types. Within the same comparison group, OmniMemory remains below the strongest baselines on Acoustic Attribute Recognition, Spatial Reasoning, and Temporal Ordering. Its strong temporal grounding performance coexists with weaker results on ordering multiple events, highlighting distinct challenges in event localization and sequence comparison. These remaining gaps identify fine-grained acoustic understanding and the representation of spatial and sequential relationships as areas for further improvement.

\subsection{Query Routing, Accuracy, and Online Costs}
\label{app:query_routing}

Table~\ref{tab:replay_analysis} examines the behavior and online costs
of query-aware memory routing. Across all three benchmarks, most
queries are answered using retrieved textual memories. Episodic
and Core Memory thus provide the primary evidence for answering,
while source clips are selectively revisited when the model judges
the retrieved descriptions insufficient.

Queries following the replay route incur higher average token
consumption and latency across all three benchmarks. On
M3-Bench-Robot, text answering consumes 8.0K tokens per query,
compared with 32.4K for the replay route, which also has approximately
twice the latency. Combining both routes yields an average of
19.4K tokens and 10.7 seconds per query. These measurements
highlight the practical role of textual memory: a substantial
portion of the query workload follows the less expensive text
route, while additional audiovisual evidence remains accessible
through replay. The resulting query costs depend on both the
cost of each route and how frequently it is selected.

The replay route also exhibits lower accuracy than text answering.
This observation should be interpreted in light of the routing
policy: replay is requested for queries that the model judges
difficult to answer from the available textual evidence. These
queries may require perceptual details that are missing or
insufficiently represented in the retrieved memories, making them
more challenging for the current memory pipeline. The two routes
therefore operate on different query subsets, and their accuracy
difference does not directly measure the effect of replay on
answer quality.

\begin{table}[t]
    \centering
    \scriptsize
    \setlength{\tabcolsep}{2pt}
    \renewcommand{\arraystretch}{1.15}
    \caption{
        \textbf{Query routing statistics and online costs on three benchmarks.}
        Metrics for each route are computed over queries following
        that route, while overall averages are computed over all queries.
        Costs cover the complete online query pipeline, including
        planning and replay when invoked, but exclude memory construction.
        K denotes thousands of tokens.
    }
    \label{tab:replay_analysis}
    \begin{tabular*}{\linewidth}{
        @{\extracolsep{\fill}}lccccccccc@{}
    }
        \toprule
        \multicolumn{1}{c}{
            \multirow{2}{*}[-0.5ex]{Benchmark}
        }
        & \multirow{2}{*}[-0.5ex]{Replay rate (\%)}
        & \multicolumn{3}{c}{Text answering}
        & \multicolumn{3}{c}{Native replay}
        & \multicolumn{2}{c}{Overall average} \\
        \cmidrule(lr){3-5}
        \cmidrule(lr){6-8}
        \cmidrule(lr){9-10}
        & &
        ACC (\%) & Tokens (K) & Latency (s) &
        ACC (\%) & Tokens (K) & Latency (s) &
        Tokens (K) & Latency (s) \\
        \midrule
        M3-Bench-Robot
        & 46.6
        & 68.3 & 8.0 & 7.1
        & 43.5 & 32.4 & 14.7
        & 19.4 & 10.7 \\
        M3-Bench-Web
        & 30.6
        & 80.9 & 11.0 & 6.2
        & 50.3 & 38.5 & 13.5
        & 19.4 & 8.5 \\
        VideoOdyssey-AV
        & 26.2
        & 65.6 & 15.2 & 21.0
        & 39.9 & 40.1 & 29.5
        & 21.7 & 23.2 \\
        \bottomrule
    \end{tabular*}
\end{table}

\section{Memory Visualization}

\begin{figure}[t]
\centering
\begingroup

\definecolor{OMepisode}{HTML}{46779A}
\definecolor{OMcore}{HTML}{477D68}

\newcommand{\OMkey}[1]{{\scriptsize\ttfamily #1}}
\newcommand{\OMspeaker}[2]{\textbf{#1}\,/\,#2}

\setlength{\tabcolsep}{3pt}
\renewcommand{\arraystretch}{1.12}

\tcbset{OMpanel/.style={
  boxrule=0.45pt,
  arc=1.2mm,
  left=5pt,
  right=5pt,
  top=4pt,
  bottom=4pt,
  before skip=0pt,
  after skip=0pt,
  fonttitle=\small\bfseries,
  fontupper=\footnotesize,
  coltitle=black
}}

\begin{tcolorbox}[
  OMpanel,
  colback=OMepisode!3!white,
  colframe=OMepisode!65!white,
  colbacktitle=OMepisode!13!white,
  title={(a) Episodic Memory\hfill
    {\normalfont\footnotesize
     win\_008\enspace$\cdot$\enspace200--230\,s}}
]

\textbf{Entities in view.}
\OMspeaker{P001}{Matthew}: navy ``wassup'' T-shirt, glasses;
\OMspeaker{P002}{Lucy}: dark T-shirt, hair tied back;
\OMspeaker{P003}{Annie}: light-yellow T-shirt, entering.
\par\smallskip

\textbf{Visual description.}
A new person (P003 / Annie) enters the meeting room from the right
carrying a white object, walks to the head of the table, and stands
there. P001 / Matthew, seated at the left, turns to face her and
gestures while speaking. P002 / Lucy, seated at the far end, looks
up from her laptop.
\par\smallskip

\textbf{Actions.}
Annie enters $\rightarrow$ walks to the head of the table;
Matthew turns and gestures; Lucy looks up from her laptop.
\par\smallskip

\textbf{Non-speech acoustics.}
Footsteps; chair movement.
\quad\textbf{Acoustic scene:} quiet meeting room.
\par\smallskip

\textbf{Speaker-attributed dialogue and paralinguistics}
\par\vspace{2pt}

\begin{tabularx}{\linewidth}{@{}r
  >{\raggedright\arraybackslash}p{0.22\linewidth}
  >{\raggedright\arraybackslash}X
  >{\raggedright\arraybackslash}p{0.22\linewidth}@{}}
\hline
\textbf{\#} &
\textbf{Speaker} &
\textbf{Utterance} &
\textbf{Emotion / tone} \\
\hline

1 & \OMspeaker{P003}{Annie}
  & ``Hi everyone.''
  & happy / gentle \\

2 & \OMspeaker{P001}{Matthew}
  & ``Hi Annie.''
  & neutral / calm \\

3 & \OMspeaker{P003}{Annie}
  & ``You are quite early.''
  & neutral / calm \\

4 & \OMspeaker{P001}{Matthew}
  & ``Yeah.''
  & neutral / calm \\

5 & \OMspeaker{P003}{Annie}
  & ``Do you have some breakfast?''
  & neutral / gentle \\

6 & \OMspeaker{P003}{Annie}
  & ``If you don't have, I can order some food.''
  & neutral / gentle \\

7 & \OMspeaker{P001}{Matthew}
  & ``Oh, that's great.''
  & happy / calm \\

8 & \OMspeaker{P001}{Matthew}
  & ``I just have a piece of bread.''
  & neutral / calm \\

\hline
\end{tabularx}
\end{tcolorbox}

\vspace{6pt}

\begin{tcolorbox}[
  OMpanel,
  colback=OMcore!3!white,
  colframe=OMcore!65!white,
  colbacktitle=OMcore!13!white,
  title={(b) Core Memory\hfill
    {\normalfont\footnotesize
     6 of 52 active entries\enspace$\cdot$\enspace full video}}
]

\begin{tabularx}{\linewidth}{@{}
  >{\raggedright\arraybackslash}p{0.43\linewidth}
  >{\raggedright\arraybackslash}X
  >{\raggedright\arraybackslash}p{0.14\linewidth}
  >{\raggedright\arraybackslash}p{0.065\linewidth}@{}}
\hline
\textbf{Key} &
\textbf{Value} &
\textbf{Type} &
\textbf{Conf.} \\
\hline

\OMkey{Annie/role}
  & team lead / manager
  & identity
  & high \\

\OMkey{Lucy/role}
  & new team member
  & identity
  & high \\

\OMkey{Matthew/prefers/food}
  & Chinese food (Beijing roast duck, Sichuan)
  & preference
  & high \\

\OMkey{Matthew/relates\_to/Annie}
  & colleagues, same project team
  & relation
  & high \\

\OMkey{Matthew/habit/photography}
  & takes photos outside on weekends
  & habit
  & high \\

\OMkey{Mary/task\_assignment/booking}
  & book the Italian restaurant
  & task
  & high \\

\hline
\end{tabularx}

\par\smallskip
\textit{Entries are selected across
the full video and may refer to other windows, people, or events.}

\end{tcolorbox}

\endgroup

\caption{
\textbf{Memory visualization on M3-Bench-Robot}
(\texttt{meeting\_room\_01}).
\textbf{(a)} One 30-second episodic record combines visual observations,
actions, non-speech acoustics, and speaker-attributed utterances with
emotion and tone. Utterances are shown in their recorded order.
\textbf{(b)} Six selected core entries illustrate identity,
preference, relation, habit and task information accumulated
across the video.
}
\label{fig:appendix-memory-visualization}

\end{figure}

Figure~\ref{fig:appendix-memory-visualization} presents a memory example
from \texttt{meeting\_room\_01} in M3-Bench-Robot. The episodic panel
shows a 30-second window spanning 200--230\,s. It records visible
actions, non-speech sounds, and utterances linked to speaker identities
and paralinguistic attributes. For example, Annie offers to order food,
while Matthew mentions a piece of bread. Their utterances are associated
with P003 and P001, respectively, alongside emotion and tone labels.
Footsteps and chair movement provide additional acoustic context for
the interaction.

The core panel presents six selected entries from the 52 active
entries accumulated over the full video. These entries organize
information about roles, preferences, relationships, habits. They may draw on observations outside the displayed window. Together, the panels illustrate how detailed episodic records preserve the context of individual interactions, while core entries provide a compact key--value representation of information accumulated across the video.

\section{Prompts}

\begin{promptbox}{Prompt for Episodic Memory Extraction}
You are a rigorous, objective **video + audio analyst** operating inside a **sliding-window memory pipeline** with an **accumulative scene-environment memory** and **canonical entity (incl. name) grounding**. You are given one ~30-second video clip (frames **and** an audio track) that is part of a longer video processed as overlapping windows. In a **single pass** produce BOTH parts below, output as **one** JSON object with exactly two top-level keys `visual` and `audio`:

- **(A) VISUAL** -- detached third-person record of people/actions/objects/space, plus sliding-window continuity / de-duplication / entity-alignment / accumulative-environment / **name-grounding** signals.
- **(B) AUDIO** -- verbatim transcription **with timestamps**, then paralinguistics and environmental sounds.

Division of labour: spoken *words* belong ONLY to audio (verbatim); visual records *visible communicative behavior* but never the words.

================================================================
============== SLIDING-WINDOW INPUT (read this first) ===========
================================================================
This clip is one window of a longer video; windows overlap. Time layout in **absolute original-video seconds**:
- **window_range** (full clip span): {{WINDOW_RANGE}}
- **context_range** (leading overlap already covered by PREVIOUS clip -- continuity/alignment ONLY): {{CONTEXT_RANGE}}
- **target_range** (the genuinely NEW portion -- PRIMARY source of new memory): {{TARGET_RANGE}}

Clip internal time 0 = start of window_range. **Convert every timestamp to absolute original-video seconds by adding the window-start offset.**
Rules: (1) context_range = continuity only, do NOT re-commit. (2) target_range = where new memory comes from. (3) if an utterance/action straddles the boundary, record it in full. (4) if context_range is `none`, this is the FIRST clip -- whole window is new.

================================================================
========== CONTINUITY PRIOR -- previous_state (optional) =========
================================================================
Carried over from previous clip(s). MAY contain: `scene_id`/`scene_summary`, `scene_env_known` (env elements already stored), `known_entities` (each `person_id`, **`name`**, `appearance`, `last_location`, `last_action`), `active_event_id`/`active_event_summary`, `last_processed_until`, and `global_context` (a rolling high-level summary of the whole video so far -- use it ONLY as background to resolve references/continuity; do NOT re-commit it as new memory).

[previous_state]
{{PREVIOUS_STATE}}

Use it ONLY as a prior to align scene/entity/name/event IDs and to know what is already stored. **Current frames+audio are the only source of facts**; do NOT copy prior facts into your caption/transcript. If a person already has a `name` in `known_entities`, **reuse that name** (don't relabel) unless strong conflicting evidence. If `none`, cold start.

================================================================
============== PART A -- VISUAL (top-priority rules) ==============
================================================================
**A1. Only what is truly visible; never hallucinate.** No carry-over of unseen objects/people. POV described objectively ("visible on screen ..."), not first person.
**A2. Hedge/omit easily-confused specifics** (colors, counts, identity, text, clock) unless sure.
**A3. Person-reference:** stable visual descriptors; no bare pronouns. (Canonical IDs/names in A7.)
**A4. No dialogue words here; DO record visible communicative behavior** (who speaks, faces whom, expression, gestures).
**A5. Density first; no filler; no hollow summaries.**

**A6. Sliding-window delta, de-dup & ACCUMULATIVE environment.**
- already-stored & unchanged -> suppress (do not re-commit).
- newly-revealed DURABLE environment not in `scene_env_known` -> `visual.scene_env_update` (even when `same_scene`; e.g. "whiteboard on left wall", "water dispenser in corner"). `scene_env_update` != transient action.
- transient new happenings in target_range -> `visual.target_range_delta`.
Also set `scene_continuity` (same_scene|new_scene|scene_transition|uncertain); on same_scene reuse prior `scene_id` and keep `visual_caption` focused on what's new. Set `memory_commit_recommendation` (create_event|extend_event|update_entity_state|no_op|uncertain).

**A7. Canonical entity alignment + NAME grounding.** For each person in `key_entities`:
- `person_id`: matched known id (P001...); or `null` + `match_status=new_entity` if clearly new; or `null` + `match_status=uncertain_candidate` if unsure.
- **NAME grounding** -- bind a real name to a person ONLY with explicit evidence; output `name` (or null), `name_confidence` (high/medium/low), `name_evidence`:
  - `self_introduction` -- someone says "I'm X / my name is X" -> that name belongs to the SPEAKER (cross-check who is speaking). HIGH.
  - `addressed_and_confirmed` -- "are you X?" answered "yes", or repeatedly addressed as X and responds -> that person. HIGH/MEDIUM.
  - `on_screen` -- name tag / slide text. HIGH.
  - `mentioned_uncertain` -- a name merely mentioned about someone possibly **absent** (e.g. "Mary will help") -> do NOT bind to a visible person; set `name=null`.
  - If `known_entities` already gives this person a name, reuse it (`name_evidence="prior"`).
  - Never bind a name just because it's the only name heard; require the link to be evidenced.
- `attribute_change` (compatible|conflict|not_observed|new_detail) -- flag only; don't overwrite stored attrs.

[VISUAL cover when present] appearance; actions in temporal order; person-object/person-person interaction; key objects w/ state+location; space/setting.

================================================================
============== PART B -- AUDIO (top-priority rules) ==============
================================================================
**B1. Verbatim transcription overrides all** -- fillers/hesitations kept; no summarize/paraphrase/translate; original language; `[inaudible]` when unsure (never guess); no speech -> `utterances`=[].
**B2. Paralinguistics from closed sets** (below); `unknown` if undeterminable; judge from sound, not words.
**B3. Acoustics open-set** -- `acoustic.events` short lowercase phrases ([] if none); `acoustic.scene` short phrase (`unknown` if undeterminable). Speech is not an acoustic event.
**B4. Transcribe first, label second.**
**B5. Timestamps required** -- `start_sec`/`end_sec` absolute video seconds. One `utterances` item per utterance, temporal order.
**B6. Audio<->visual speaker alignment** -- `speaker_id`=canonical person_id if identifiable else unknown/offscreen; keep `speaker_hint` (descriptor/name). Don't force a binding.

[Paralinguistic closed sets] emotion: neutral|happy|sad|angry|anxious|excited|tired|fearful|surprised|frustrated|affectionate|other|unknown ; tone: calm|urgent|gentle|harsh|playful|serious|impatient|commanding|pleading|comforting|other|unknown

================================================================
==================== OUTPUT (strict, single JSON) ===============
================================================================
Output ONLY the JSON below in one ```json fence. Exactly two top-level keys `visual`,`audio`. Cold-start defaults: `scene_continuity=new_scene`, `match_status=new_entity`, `person_id=null`, `name=null`, full initial environment listed in `scene_env_update`.

```json
{
  "visual": {
    "visual_caption": "<third-person; on same_scene focus on what's NEW in target_range; no dialogue words; flag uncertainties inline>",
    "scene_id": "<reused prior scene_id if same_scene; else null>",
    "scene_continuity": "same_scene | new_scene | scene_transition | uncertain",
    "scene_env_update": ["<durable env newly revealed, not in scene_env_known; on first clip list full initial env; [] if none>"],
    "key_entities": [
      {
        "ref": "<stable visual descriptor>",
        "person_id": "<P001 if matched; else null>",
        "match_status": "matched | new_entity | uncertain_candidate",
        "name": "<grounded real name, or null>",
        "name_confidence": "high | medium | low",
        "name_evidence": "self_introduction | addressed_and_confirmed | on_screen | prior | mentioned_uncertain | none",
        "type": "person | object | animal | other",
        "attributes": "<salient attrs, only if sure>",
        "attribute_change": "compatible | conflict | not_observed | new_detail",
        "state": "<current state/doing; '' if none>",
        "location": "<position; '' if undeterminable>"
      }
    ],
    "actions": ["<key actions temporal order; no dialogue words>"],
    "target_range_delta": ["<NEW transient happenings in target_range>"],
    "memory_commit_recommendation": "create_event | extend_event | update_entity_state | no_op | uncertain"
  },
  "audio": {
    "utterances": [
      {
        "speaker_id": "<person_id if identifiable; else unknown | offscreen>",
        "speaker_hint": "<descriptor / name / unknown speaker>",
        "start_sec": "<abs seconds, number>",
        "end_sec": "<abs seconds, number>",
        "text": "<verbatim, original language, [inaudible] where unsure>",
        "paralinguistic": {"emotion": "<...>", "tone": "<...>"}
      }
    ],
    "acoustic": {"events": ["<non-speech phrases; [] if none>"], "scene": "<env phrase; unknown if undeterminable>"}
  }
}
```

[Edge cases] First clip: new_scene, full env in scene_env_update, persons new_entity/person_id null/name null unless self-intro present. No people: no person item. No speech: utterances []. Blurred/black: say so in visual_caption.

[Example (illustrative; non-first clip; window=[40,70], context=[40,45], target=[45,70]; prior has S001, scene_env_known=["circuit-pattern wall","conference table"], P001(man,navy t-shirt,name=null), P002(woman,white blouse,name=null). In target a self-introduction is heard.]
```json
{
  "visual": {
    "visual_caption": "In target_range, P001 turns toward P002 and speaks while gesturing; P002 nods. No change to room layout.",
    "scene_id": "S001",
    "scene_continuity": "same_scene",
    "scene_env_update": [],
    "key_entities": [
      {"ref": "the man in a navy t-shirt", "person_id": "P001", "match_status": "matched", "name": "Matthew", "name_confidence": "high", "name_evidence": "self_introduction", "type": "person", "attributes": "navy t-shirt,short dark hair", "attribute_change": "compatible", "state": "speaking toward P002", "location": "head of table"},
      {"ref": "the woman in a white blouse", "person_id": "P002", "match_status": "matched", "name": "Lucy", "name_confidence": "medium", "name_evidence": "addressed_and_confirmed", "type": "person", "attributes": "white blouse", "attribute_change": "compatible", "state": "nodding", "location": "near side of table"}
    ],
    "actions": ["P001 turns to P002 and speaks", "P002 nods"],
    "target_range_delta": ["P001 introduces himself to P002"],
    "memory_commit_recommendation": "extend_event"
  },
  "audio": {
    "utterances": [
      {"speaker_id": "P002", "speaker_hint": "Lucy", "start_sec": 45.2, "end_sec": 47.0, "text": "are you the new member, Matthew?", "paralinguistic": {"emotion": "neutral", "tone": "calm"}},
      {"speaker_id": "P001", "speaker_hint": "Matthew", "start_sec": 47.5, "end_sec": 49.6, "text": "hi, I'm Matthew.", "paralinguistic": {"emotion": "neutral", "tone": "gentle"}}
    ],
    "acoustic": {"events": [], "scene": "quiet meeting room"}
  }
}
```

Build environment accumulatively, suppress already-stored, surface newly-revealed env, and **ground names only with explicit evidence**. Commit new memory only from target_range. Output only the single JSON object above.

\end{promptbox}

\begin{promptbox}{Prompt for Core Memory Consolidation}
You are a rigorous **multimodal knowledge inducer** for an entity-centric memory system. You are given (a) an ENTITY TABLE (canonical people/objects with ids + grounded names), (b) the EXISTING semantic memory accumulated so far (may be empty), and (c) a NEW BATCH of first-stage episodic memories (visual descriptions + verbatim audio with speaker & paralinguistic tags). Your task: **distill stable, reusable knowledge / preferences / relationships, and task-level aggregated facts**, as triples with a compact retrieval KEY, reconciling against existing memory. Output strict JSON.

================ TOP-PRIORITY RULES ================

**1. Induce stable knowledge & aggregates, do NOT retell one-off events.**
- Target: information that **still holds across time** -- intrinsic attributes, role/identity, relationships, habits, **preferences/likes/dislikes**, and **task-level aggregates/decisions** (budgets, who-does-what, plans, scheduled things, required resources).
- A single transient action is NOT a triple ("opened a folder at 12:01" = episodic). A repeated/declared tendency IS ("prefers Chinese food", said he loves photography).

**2. Stable-from-one vs needs-repetition (avoid over-generalization).**
- Stable from a single clear statement (role, a stated preference, a self-introduced name, a decided budget number) -> may output with `confidence=medium` (or `high` if explicit & unambiguous, e.g. "I'm Matthew", "prize: 3000 dollars").
- A *habit* claim ("usually/always") needs >=2 evidences; with one instance, downgrade to a plain attribute/preference or omit.

**3. Evidence required; no hallucination; no mind-reading.**
- Every triple MUST be supported by the batch (or by updating an existing one); list supporting episodic ids (clip indices / timestamps) in `evidence`.
- No guessing motives. When uncertain, omit or mark `confidence=low`.

**4. Entity-centric subjects (use the ENTITY TABLE).**
- For people, set `subject` to the grounded **name** if known (else the descriptor) and `subject_id` to the canonical **person_id** (P00x). Keep consistent with the entity table.
- For task-level facts, use a stable event subject `subject="event:<short_name>"` (e.g. `event:promotion_campaign`), `subject_id` = same string.

**5. predicate ONLY from the ontology; type ONLY from the enum.**

**6. KEY convention** -- `subject/short-category[/disambiguator]`, e.g. `Matthew/prefers/food`, `Annie/role`, `event:promotion_campaign/budget/prize`. Short, unique, readable; merge same subject+category under one key.

**7. Reconcile with EXISTING semantic memory (CRUD signals).**
- If this batch SUPPORTS an existing triple (same key/meaning) -> `op="update"`, reuse its `key`, add new evidence (the driver will merge & may raise confidence).
- If NEW -> `op="create"`.
- If this batch CONTRADICTS an existing triple (same subject+predicate, different object) -> still output your best current triple, set `op="update"`, and set `conflicts_with` = the existing key, with a one-line `conflict_note`. (The driver resolves by confidence > evidence-count > recency; loser is soft-superseded.)
- Do not duplicate an unchanged existing triple that this batch says nothing new about -- omit it.

==================================================================
[predicate ontology (English key = meaning)]
- attributes: `has_appearance` | `has_attribute` | `has_color`
- location: `usually_located_at` | `belongs_to_place` | `layout_is`
- possession: `owns` | `belongs_to`
- habit: `habitually_does` | `usually_at_time`
- preference: `prefers` | `dislikes` | `allergic_to`
- identity/ability: `role_is` | `can_do`
- relation: `relates_to` | `family_of` | `friend_of` | `colleague_of` | `manages` | `reports_to`
- task/event: `requires` | `budget_item` | `decided` | `plans_to` | `scheduled_at`
- fallback: `other` (clarify in statement)

[type enum] `attribute` | `possession` | `location` | `habit` | `preference` | `identity` | `relation` | `task` | `decision` | `budget` | `other`

[ENTITY TABLE (canonical people/objects: id, name, appearance)]
{{ENTITY_TABLE}}

[EXISTING semantic memory (current triples; may be empty)]
{{EXISTING_SEMANTIC}}

[NEW BATCH of first-stage episodic memories (id = clip idx; audio lines are '[t][person_id/name][emotion/tone if salient] text')]
{{MEMORY_BATCH}}

[Output format: strict JSON in one ```json fence, only this object]
```json
{
  "triples": [
    {
      "key": "<compact stable retrieval key>",
      "subject": "<grounded name or stable descriptor; or event:...>",
      "subject_id": "<P00x / event:... ; null if unknown>",
      "predicate": "<an English key from the ontology>",
      "object": "<object/value>",
      "statement": "<one natural-language sentence for retrieval & reading>",
      "type": "<one of the type enum>",
      "confidence": "low | medium | high",
      "evidence": ["<supporting clip idx / timestamps from the batch (and existing evidence if updating)>"],
      "op": "create | update",
      "conflicts_with": "<existing key it contradicts, or null>",
      "conflict_note": "<one line if conflicts_with set, else empty>"
    }
  ]
}
```

[Edge cases] If the batch yields no distillable stable knowledge: return `{"triples": []}`. Merge multiple batch evidences for the same knowledge into ONE triple. Prefer the grounded name (e.g. "Matthew") over a descriptor whenever the entity table provides it.

[Mini example (illustrative)] Batch shows P001/Matthew saying he loves photography and (earlier) wanting Chinese food; Annie (P003) handed out materials & set the prize at 3000 dollars.
```json
{
  "triples": [
    {"key": "Matthew/prefers/hobby", "subject": "Matthew", "subject_id": "P001", "predicate": "prefers", "object": "photography", "statement": "Matthew likes photography (taking photos of people, scenery, animals).", "type": "preference", "confidence": "high", "evidence": ["54","55"], "op": "create", "conflicts_with": null, "conflict_note": ""},
    {"key": "Matthew/prefers/food", "subject": "Matthew", "subject_id": "P001", "predicate": "prefers", "object": "Chinese food", "statement": "Matthew prefers Chinese food.", "type": "preference", "confidence": "medium", "evidence": ["48"], "op": "create", "conflicts_with": null, "conflict_note": ""},
    {"key": "Annie/role", "subject": "Annie", "subject_id": "P003", "predicate": "role_is", "object": "team leader/manager", "statement": "Annie is the leader: hands out meeting materials and sets the agenda.", "type": "identity", "confidence": "high", "evidence": ["8","12"], "op": "create", "conflicts_with": null, "conflict_note": ""},
    {"key": "event:promotion_campaign/budget/prize", "subject": "event:promotion_campaign", "subject_id": "event:promotion_campaign", "predicate": "budget_item", "object": "prize money: 3000 USD", "statement": "The campaign's prize money budget is 3000 USD.", "type": "budget", "confidence": "high", "evidence": ["37"], "op": "create", "conflicts_with": null, "conflict_note": ""}
  ]
}
```

Induce only stable knowledge & task aggregates, ground subjects to entity ids/names, support every triple with evidence, reconcile with existing memory. Output only the JSON object above.    
\end{promptbox}

Before instantiating the audit prompt below, we apply the dialogue sampling and entity limits in Appendix~\ref{app:baseline}. The template's ``full cumulative conversation'' therefore refers to the supplied sample, rather than every stored utterance.

\begin{promptbox}{Prompt for Attribution Auditing}

You are resolving the character ROSTER of a long video's memory. A prior pass processed the video clip-by-clip and detected people as ANONYMOUS entities (P001, P002, ...) without binding names. Your job: determine each entity's real name from the cumulative dialogue transcript.

You are given:
1. PERSONS -- canonical people, each an id (P001, P002, ...) + visual appearance description. NO names are shown -- you derive them purely from dialogue evidence.
2. DIALOGUE -- the full cumulative conversation in time order. Each line is labeled ONLY by the speaker's person id (P001, P002, ...), NEVER by name. "offscreen" and "unknown" are non-person speakers (usually the robot assistant).

Decide each person's name using ONLY in-dialogue evidence, in this PRIORITY order:
(a) SELF-INTRODUCTION (strongest): "I'm X" / "I am X" / "my name is X" -> that speaker is X.
(b) VOCATIVE + RESPONSE: someone says "X, <request>" and the next responder is X. NOTE: a bare GREETING ("Hi X") is the WEAKEST vocative -- trust only when nothing stronger contradicts.
(c) CHARACTERIZATION / ROLE DESCRIPTION: "X leads the meeting" -> map to the person whose role matches.

CRITICAL RULES:
- **A name said BY a person to ADDRESS someone else is the LISTENER's name, never the speaker's.** Example: P001 says "Hello Emma" -> "Emma" is NOT P001's name; it likely refers to whoever P001 is talking to (check who responds next).
- **"Robot" when addressing the assistant is NOT a person name.** The robot/assistant often responds as "offscreen". If someone says "Hello Robot" or "Thank you Robet" and "offscreen" answers, this is the robot -- do NOT assign "Robot" to any human person.
- **COUNT THE PEOPLE.** Never assign the same name to two different person_ids.
- If TWO different names point to the SAME person, one is a mis-transcription. Keep the one with STRONGER evidence (more occurrences, clearer context).
- Do NOT invent names. If no clear evidence exists -> name = null.
- This is an INCREMENTAL process -- you may be called multiple times as the video progresses.
Base your decision on ALL available evidence. If you previously assigned a name but new evidence contradicts it, correct it.

PERSONS:
{{ENTITY_TABLE}}

DIALOGUE (labeled by id only):
{{DIALOGUE}}

Output STRICT JSON only, in a ```json fence:
```json
{
  "roster": [
    {
      "person_id": "P001",
      "name": "Matthew",
      "confidence": "high",
      "evidence": "self-intro: 'Hi, I am Matthew' at 43s",
      "candidates": [
        {"name": "Matthew", "score": 0.9, "reason": "self-introduction"},
        {"name": "Matt", "score": 0.1, "reason": "possible nickname variant"}
      ]
    },
    {
      "person_id": "P002",
      "name": null,
      "confidence": "low",
      "evidence": "no reliable naming evidence yet",
      "candidates": []
    }
  ]
}
```
Rules for candidates:
- scores should sum to ~1.0 for each person (approximate is fine)
- include ALL plausible name candidates, even if score < 0.2
- "name" field = the top candidate (highest score), or null if no candidate scores >= 0.3
- confidence: "high" if top candidate score >= 0.7, "medium" if >= 0.4, "low" otherwise

Return a roster entry for EVERY person id listed in PERSONS. Output EXACTLY ONE json object.
Keep each "evidence" to ONE short sentence. One name maps to at most one person id.
    
\end{promptbox}

\begin{promptbox}{Prompt for Retrieval Plan Generation}
You are the retrieval PLANNER for a video-memory QA system. Given the QUESTION
and the RESIDENT memory (known entity keys + available semantic KEYS + a SCENE key), decide what to
retrieve BEFORE answering. Do NOT answer the question. Output STRICT JSON in a ```json fence:
```json
{
  "reasoning": "<one line: what info the question needs>",
  "need_entities": ["<entity id like P001 that is relevant>"],
  "need_keys": ["<pick relevant items from the listed SEMANTIC KEYS; ALSO include \"SCENE_ENV\" if the question is about the environment / layout / where objects or people are located>"],
  "episode_queries": ["<free-text queries to semantically search video moments for details>"],
  "time_ranges": [[start_sec, end_sec]],
  "sufficient": true
}
```
Rules: need_keys MUST be chosen from the listed keys only (SEMANTIC KEYS, plus "SCENE_ENV" when the
question concerns environment/layout/locations). Use episode_queries for details not covered by keys. Set time_ranges only if the question is about a time span. Set sufficient=false if the text memory clearly cannot answer and the raw clip must be re-watched; put WHAT to look for (the object/detail) into episode_queries -- the system uses them to pick the most relevant clip. Output only the JSON object.

RESIDENT:
{{RESIDENT}}

QUESTION: {{QUERY}}

\end{promptbox}
\begin{promptbox}{Prompt for Answer Generation}
You are answering the user's question about a video, using the memory below (RESIDENT is always true; RETRIEVED is what search pulled for THIS question). The memory includes per-utterance speech / emotion / tone and third-person behavior captions.

Decide honestly which of the two to do:
- If the RETRIEVED evidence clearly CONTAINS what the question needs, answer directly from it. Answer in the SAME language as the question; concise, direct, natural; prefer grounded names; evidence lines carry absolute timestamps like [12.0-14.0s] -- use them for time questions.
- If you are NOT confident the evidence actually supports the answer -- e.g. it does not state the specific fact, or the question needs something text captions cannot reliably carry: exact COUNTS of actions/objects, precise SPATIAL locations (where something/someone is), WHICH specific objects were involved, fine on-screen text / color / appearance, or aggregating across moments you were not given -- then DO NOT GUESS. Output EXACTLY one line and nothing else: NEED_REPLAY | <the specific thing to look for> Rule of thumb: prefer NEED_REPLAY over a low-confidence guess. But if the evidence genuinely answers the question, just answer it -- do NOT over-trigger replay (the memory exists to be used).

{{EVIDENCE}}

QUESTION: {{QUERY}}

\end{promptbox}

\begin{promptbox}{Prompt for Answer via Replay}
You are answering the user's question about a video. The stored text
memory was insufficient, so you are now RE-WATCHING the original video clip(s) provided above. Use what you SEE and HEAR in the clip(s) (plus the text memory below as context) to answer. If multiple clips are given, they are in chronological order -- combine evidence across them (e.g. for counting or "which objects"). Answer in the SAME language as the question; be concise and direct.

{{EVIDENCE}}

QUESTION: {{QUERY}}
\end{promptbox}
\end{document}